\documentclass[10pt,twocolumn,letterpaper]{article}

\usepackage[pagenumbers]{cvpr} 

\usepackage{multirow}
\usepackage{tikz}
\usepackage{booktabs}
\usepackage{xcolor}
\usepackage{colortbl}
\usepackage{graphicx}
\usepackage{rotating}
\usepackage{comment}
\usepackage{array}
\usepackage{tabularx}

\usetikzlibrary{positioning, arrows.meta, fit, backgrounds, calc, shapes.multipart}

\usepackage{xcolor}
\definecolor{mygreen}{RGB}{46, 139, 87}
\definecolor{ours}{RGB}{226,238,252}
\definecolor{indom}{gray}{0.90}

\newcommand\blfootnote[1]{%
  \begingroup
  \renewcommand\thefootnote{}\footnote{#1}%
  \addtocounter{footnote}{-1}%
  \endgroup
}

\definecolor{cvprblue}{rgb}{0.21,0.49,0.74}
\usepackage[pagebackref,breaklinks,colorlinks,allcolors=cvprblue]{hyperref}

\def\confName{CVPR}
\def\confYear{2027}

\title{Generalist VLMs Are (Almost) Natural Earth Observers}
\author{Niccolo Avogaro\\
IBM Research\\
ETH Zürich\\
\and
Adrian Selk\\
IBM Research\\
\and
Li Mi\\
ETH Zürich\\
\and
Benedikt Blumenstiel\\
IBM Research\\
ETH Zürich\\
\and
Konrad Schindler\\
ETH Zürich\\
\and
Mattia Rigotti\\
IBM Research\\
}

\begin{document}
\maketitle
\begin{abstract}
Vision-Language Models (VLMs) promise to replace fragmented, task-specific remote sensing pipelines with a single framework that aligns diverse sensors and image sequences to language. 
However, because each new geospatial VLM changes the encoder, dataset, and training recipe all at once, it is difficult to ascertain which design choices actually matter. 
We study this through a controlled analysis with $\approx$10M training instructions, distributed over 28 evaluation tracks and six downstream use cases, where we fix the VLM backbone and training setup, isolating the contribution of bespoke geospatial encoders. 
Surprisingly, we find that an off-the-shelf VLM, without dedicated encoder for geospatial data, already establishes a strong baseline for Earth observation. The frustratingly simple trick is to render non-RGB bands as additional three-channel images and process them within the same multi-image context.
Fine-tuning a generic VLM with this RGB re-projection and LoRA matches or surpasses custom multi-modal architectures, both at million-sample scale and in few-shot settings with as few as 128 labels. Moreover, while fine-tuning to a specific geospatial domain does not guarantee zero-shot transfer, the associated adapters are highly reusable and straightforward to update for a new domain.
\end{abstract}
    
\section{Introduction}
\label{sec:intro}

\blfootnote{Correspondence to: $<$\textit{niccolo.avogaro1@ibm.com}$>$.}
The remote sensing community has rapidly adopted the Vision-Language Model (VLM) paradigm to interpret large satellite and aerial archives. By aligning arbitrary sensor modalities and image sequences to natural language, VLMs can, in theory, unify nearly the entire Earth observation workflow in a single solution, including classification, visual grounding, local and global captioning, and change detection. In this work, we challenge the prevailing practice of building bespoke geospatial VLMs, and find, surprisingly, that under the right conditions Earth observation (EO) comes \textit{almost naturally} to an off-the-shelf VLM.

\begin{figure}[t]
  \centering
  \includegraphics[width=\columnwidth]{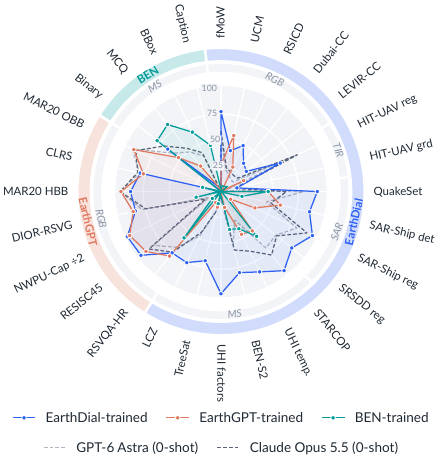}
  \caption{\textbf{Million-sample adapters are specialists of their own corpus, but do not transfer beyond.} RGB Re-projection adapters trained on EarthDial, EarthGPT or BigEarthNet.txt (solid) and two zero-shot frontier models (dashed) on all 28 tracks (one primary metric each, \cref{tab:transfer_full}; NWPU-Cap CIDEr-D halved). Each adapter excels on its own suite but drops sharply on most tracks of the others; reusing that expertise requires adaptation (\cref{sec:contrib_2}).}
\label{fig:radar}
\end{figure}

A growing number of specialized geospatial VLMs (GeoVLMs)~\citep{soni2025earthdial,zhang2024earthgpt,kuckreja2024geochat,luo2024skysensegpt,ge2025rsteller,shu2025earthmind,muhtar2024lhrs,irvin2025teochat,shabbir2025geopixel} report large gains on domain-specific benchmarks. To get there, the prevailing approach employs bespoke architectures, dedicated encoders or fusion modules for SAR and multispectral data, and carefully curated multi-stage training recipes. These choices are motivated by understandable constraints: multispectral imagery has more channels than a three-channel RGB tokenizer can ingest; SAR backscatter is a calibrated physical quantity; ground sampling distance varies by orders of magnitude across sensors; etc. 

Still, recent evaluations point to two weaknesses in this approach. First, specialized geospatial models do not transfer well: when applied to sensors, tasks, or geographies absent from their training data, they often trail off-the-shelf generalist models~\citep{herzog2026bigearthnet, an2026choice, danish2025geobench, wang2025xlrs, xu2025specialized}, suggesting that to some degree they may be overfitting the specific training distribution rather than learning generic capabilities. Second, because each new geospatial VLM changes the vision encoder, instruction corpus, and training recipe at once, it is unclear which design choices actually matter and what constitutes a sound baseline. This is a growing concern in the broader Earth observation community: a recent audit of 152 geospatial foundation-model papers finds that architectural changes are routinely bundled with changes in training data, and that reported scores for the same model, benchmark and protocol can differ by tens of points~\citep{corley2026no}.

To understand why these models struggle, we take a step back to establish a clean baseline through a controlled study. We target three established large-scale training datasets and evaluation suites from the literature (EarthDial~\cite{soni2025earthdial}, EarthGPT~\cite{zhang2024earthgpt}, and BigEarthNet.txt~\cite{herzog2026bigearthnet}; $\approx$10M instructions, 28 evaluation tracks) alongside six smaller downstream use cases. Holding the language backbone (Qwen3-VL~\citep{bai2025qwen3}), data and training configuration fixed, we conduct a controlled study to see which design choices drive performance; particularly, how bespoke vision encoders (e.g., DINOv3-Sat, TerraMind~\citep{jakubik2025terramind}, DINOv3~\citep{simeoni2025dinov3}) compare against simply rendering non-RGB bands as additional three-channel images (re-projection). We report two surprising results:

\textbf{RGB re-projection matches or outperforms bespoke encoders, both at million-sample scale and in the few-shot setting.} Across all three million-scale instruction corpora, \emph{re-projection ranks first overall and matches every custom encoder} on thermal, SAR, and multispectral inputs within 1.1 percentage points (pp), capitalizing on the native encoder’s pretrained skills. On downstream tasks, this simple approach even outperforms on average specialist single-task TerraMind models natively trained for EO imagery. It is also highly sample-efficient: with only 128 labeled examples, it reaches 96\% of the performance attainable with full supervision ($\approx$20$\times$ more data). The gains are particularly pronounced when a re-projected view exposes features invisible in standard RGB, e.g., 20--30 pp for methane plumes.

\textbf{Large-scale training does not buy domain transfer, but a shared base model makes adaptation reusable.} Evaluated outside their training distribution, million-sample adapters across all tested encoders trail zero-shot frontier models and usually fall below the unadapted base model (\cref{fig:radar}). In other words, the bottleneck is seemingly not the vision encoder, but rather shifts in task, output format, and sensor. However, because all sensors and tasks share one common modeling framework in a generalist VLM, previously fitted adapters can still serve as initialization to boost few-shot adaptation. This knowledge recycling works not only when transferring from large-scale adapters, but also when reusing few-shot adapters trained on complementary downstream tasks and sensors, yielding 1.5--4.1 pp improvements.

Taken together, \textit{an off-the-shelf VLM is nearly an Earth Observer, in terms of both geospatial analysis skill and transferability}: (i) Simply feeding geospatial data as multi-image RGB context without any architectural modifications, and using only standard specialization with lightweight adapters, the model is competitive with custom-tailored designs; (ii) Since adaptation builds on top of an unchanged shared base model, the resulting specialists are reusable starting points for different EO settings and domains.
Moreover, our findings highlight broader challenges for the design and evaluation of GeoVLMs: a need for better generalization beyond the training corpus, even at million-sample scale; and carefully designed evaluation to correctly assess the added value of targeted geospatial extensions.

\section{Do GeoVLMs Need Bespoke Encoders?}
\label{sec:contrib_1}

\definecolor{ibm}{HTML}{2C60F5}
\newcommand{\keybox}[1]{{\setlength{\fboxsep}{0pt}\setlength{\fboxrule}{0.3pt}\fcolorbox{gray!60}{ibm!#1}{\rule{0pt}{1.6ex}\hspace{1.8ex}}}}
\newlength{\scorecolw}
\newcolumntype{S}{>{\centering\arraybackslash}p{\scorecolw}}
\newcolumntype{Y}{>{\centering\arraybackslash}X}   
\begin{table*}[t]\centering\small\setlength{\tabcolsep}{6pt}
\caption{\textbf{Re-projection matches or beats learned sensor encoders.} Learned encoders bring no meaningful gain on non-RGB inputs (re-projection is within 1.1\,pt on TIR, SAR and BEN.txt, and best on EarthDial MS), while replacing the native encoder costs most on EarthGPT. In-domain results of Qwen3-VL + LoRA per corpus and modality; each cell averages one primary metric per track (\cref{tab:transfer_full}; EarthGPT without NWPU-Cap CIDEr). \emph{Shading}: margin to best fine-tuned row in the column (\keybox{26}\,0, \keybox{13}\,5, \keybox{0}\,$\geq$10\,pt); \textbf{bold}: best. \emph{1\textsuperscript{st}}: tracks (of 28) on which the row is best, ties shared; \emph{Rank}: mean rank over the 21 tracks all five variants ran. Early fusion equals re-projection on EarthGPT (RGB only) and was not run. Intervals in \cref{tab:uncertainty}, setup in \cref{appendix:large_scale_setup}.}
\label{tab:main}\vspace{3pt}
\settowidth{\scorecolw}{EarthGPT}
\begin{tabularx}{\textwidth}{l S!{\color{white}\vrule width 1.4pt}S!{\color{white}\vrule width 1.4pt}S!{\color{white}\vrule width 1.4pt}S!{\color{white}\vrule width 1.4pt}S!{\color{white}\vrule width 1.4pt}S YY}\toprule
 & \multicolumn{4}{c}{EarthDial} & EarthGPT & BEN.txt & \multicolumn{2}{c}{\itshape Overall} \\
\cmidrule(lr){2-5}\cmidrule(lr){6-6}\cmidrule(lr){7-7}\cmidrule(lr){8-9}
Input representation & RGB & TIR & SAR & MS & RGB & MS & {\itshape 1\textsuperscript{st}} & {\itshape Avg.\ Rank} $\downarrow$ \\\midrule
\multicolumn{9}{l}{\textit{Zero-shot}}\\
\textcolor{gray}{Qwen3-VL (base)} & \textcolor{gray}{20.2} & \textcolor{gray}{40.7} & \textcolor{gray}{57.6} & \textcolor{gray}{24.5} & \textcolor{gray}{59.5} & \textcolor{gray}{26.8} & \textcolor{gray}{--} & \textcolor{gray}{--} \\
\textcolor{gray}{GPT-6 Astra} & \textcolor{gray}{24.5} & \textcolor{gray}{42.6} & \textcolor{gray}{68.5} & \textcolor{gray}{38.0} & \textcolor{gray}{83.9} & \textcolor{gray}{36.7} & \textcolor{gray}{--} & \textcolor{gray}{--} \\
\textcolor{gray}{Claude Opus 5.5} & \textcolor{gray}{28.7} & \textcolor{gray}{47.7} & \textcolor{gray}{68.4} & \textcolor{gray}{44.6} & \textcolor{gray}{85.0} & \textcolor{gray}{41.5} & \textcolor{gray}{--} & \textcolor{gray}{--} \\
\midrule\multicolumn{9}{l}{\textit{LoRA fine-tuned, in-domain}}\\
DINOv3-Web & \cellcolor{ibm!20}45.6 & \cellcolor{ibm!26}\textbf{40.6} & \cellcolor{ibm!26}\textbf{91.8} & \cellcolor{ibm!17}81.3 & \cellcolor{ibm!16}83.7 & \cellcolor{ibm!21}66.9 & \itshape 2/28 & \itshape 3.07 \\\noalign{\vskip 1.4pt}
DINOv3-Sat & \cellcolor{ibm!26}\textbf{47.9} & \cellcolor{ibm!9}33.9 & \cellcolor{ibm!26}\textbf{91.8} & \cellcolor{ibm!16}80.8 & 73.1 & \cellcolor{ibm!21}67.1 & \itshape 4/28 & \itshape 3.12 \\\noalign{\vskip 1.4pt}
TerraMind & \cellcolor{ibm!11}42.2 & \cellcolor{ibm!14}36.1 & \cellcolor{ibm!25}91.6 & \cellcolor{ibm!14}80.0 & 66.5 & \cellcolor{ibm!26}\textbf{68.9} & \itshape 8/28 & \itshape 2.64 \\\noalign{\vskip 1.4pt}
Early fusion & \cellcolor{ibm!2}38.7 & \cellcolor{ibm!16}36.6 & \cellcolor{ibm!23}90.7 & \cellcolor{ibm!7}77.3 & \cellcolor{ibm!23}\textcolor{gray}{(87.7)} & \cellcolor{ibm!23}67.6 & \itshape 1/21 & \itshape 3.83 \\\noalign{\vskip 1.4pt}
RGB reproj. & \cellcolor{ibm!23}46.6 & \cellcolor{ibm!24}39.7 & \cellcolor{ibm!25}91.5 & \cellcolor{ibm!26}\textbf{84.6} & \cellcolor{ibm!26}\textbf{87.7} & \cellcolor{ibm!23}67.8 & \textbf{\itshape 16/28} & \textbf{\itshape 2.33} \\
\bottomrule\end{tabularx}
\end{table*}

Existing research predominantly integrates multimodal Earth observation data into VLMs via learned custom encoders \cite{herzog2026bigearthnet, soni2025earthdial, zhang2024earthgpt, shu2025earthmind}. In this section, we test this paradigm in two regimes: i) at full instruction-tuning scale, where learned encoders have millions of samples to align with the language model, and ii) with a few hundred labels for individual downstream tasks, the scenario domain-specific encoders were mainly designed for. Following the controls recommended by \citet{corley2026no}, we hold the base model, training data and recipe fixed and vary only how sensor data enters the model, rerunning every baseline under the same protocol.

\subsection{Experimental Setup}

\textbf{Large scale: instruction-tuning corpora.} We evaluate across three representative corpora that capture the diversity of modalities, tasks, and sensors in the geospatial VLM literature: EarthDial~\citep{soni2025earthdial}, EarthGPT~\citep{zhang2024earthgpt}, and BigEarthNet.txt~\citep{herzog2026bigearthnet}. Each was originally curated to train a bespoke, domain-specific VLM and is large: 4.7M instruction--response pairs for BigEarthNet.txt, 4.1M for EarthDial and 0.97M for EarthGPT ($\approx$10M in total), far more than the 558K image--text pairs LLaVA-1.5 uses to align a new vision encoder~\citep{liu2024improved}. That scale gives learned encoders ample data to align their features with the language model. Their evaluation suites comprise 28 tracks spanning classification, VQA, captioning, grounding and detection across RGB, thermal, SAR and multispectral imagery, with up to 2{,}000 test samples per source (32{,}836 in total) and one primary metric per track (\cref{tab:eval_tracks}, \cref{appendix:large_scale_evaluation}). 

\textbf{Small scale: few-shot downstream tasks.} In practice, most Earth observation users do not have million-sample instruction corpora for their specific sensor or target problem. Instead, practitioners must adapt an existing model with at most hundreds of labelled examples. To test whether our baseline recipe holds also in this data-scarce regime, we fine-tune on six downstream classification benchmarks covering SAR (QuakeSet~\cite{Rege_Cambrin_2024} earthquake damage, Kuro Siwo~\cite{Bountos_2024} floods), RGB (ForestNet~\cite{irvin2020forestnetclassifyingdriversdeforestation} deforestation drivers, LandCoverNet~\cite{alemohammad2020landcovernet}), and multispectral inputs (EuroSAT~\cite{helber2019eurosat} land cover, STARCOP~\cite{starcop}  methane plumes). For each task, we train versions with $k\in\{32,64,128,256\}$ labelled samples, as well as one with the full training set (1200-18900 samples, depending on the benchmark). We report balanced accuracy over five seeds, selecting checkpoints on a fixed validation split (\cref{appendix:fewshot_setup}). 

\textbf{Base model and references.} All experiments build on Qwen3-VL~\citep{bai2025qwen3}, trained in a single stage following \citet{karamcheti24a} (\cref{appendix:large_scale_setup}); the few-shot experiments are also repeated with Gemma~4~\cite{gemmateam2026gemma4technicalreport} (\cref{appendix:gemma_few}). 
As zero-shot references, we report the unaltered Qwen3-VL and six frontier models (GPT-6 Astra~\cite{OpenAI2026_astra},  GPT-6.1 Sol~\cite{OpenAI2026_sol_6_1}, GPT-6 Luna~\cite{OpenAI2026_sol_luna}, Claude Opus~5.5~\cite{claude_opus_5_5}, Claude Sonnet~5.5~\cite{claude_sonnet_5_5}, and Gemini~3.1 Pro~\cite{gemini_pro}) for large scale experiments. 
As a specialist reference for the small scale experiments on the downstream tasks, we train single-task TerraMind classifiers~\citep{jakubik2025terramind} on all native bands of each benchmark in four configurations (ViT-B or ViT-L, frozen or fine-tuned encoder), and report the one that performs best on average across tasks, a frozen TerraMind-L, for every task (\cref{appendix:tm_baselines}). 

\begin{figure}[b]
  \centering
  \includegraphics[width=\columnwidth]{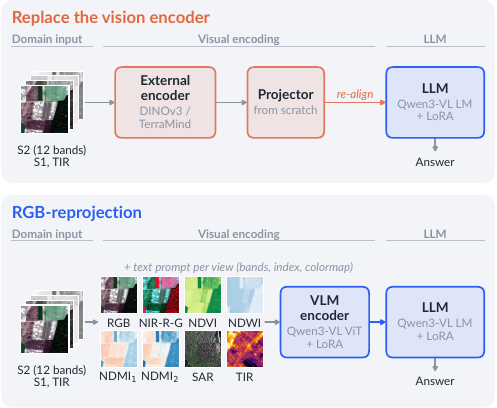}
  \caption{\textbf{Two ways of feeding sensor data to a VLM.} \emph{Top:} the native vision encoder is replaced by a frozen external ViT-L (DINOv3 or TerraMind), connected to the language model through fresh mergers that must learn to re-align its features with language; adapting the encoder through a randomly initialized connector would degrade its pretrained features~\citep{karamcheti24a}. \emph{Bottom:} RGB re-projection keeps Qwen3-VL unchanged, renders every non-RGB input as RGB views with a short text description, keeps the pretrained mergers frozen and adapts the native encoder with zero-initialized LoRA. Both variants share the language-model LoRA, data, recipe and visual tokens per image; RGB re-projection trains 35\% fewer parameters (157.3M vs.\ 241.2M).}
  \label{fig:method}
\end{figure}

\subsection{Multimodal Encoding}

\textbf{How to best feed non-RGB modalities to a VLM?} In principle, a learned encoder fitted specifically for a data modality (such as multispectral bands or SAR backscatter) should be able to preserve more information than any hand-crafted shortcut. That is the motivation for training custom foundation models for EO data~\cite{jakubik2025terramind,jakubik2023foundation,szwarcman2025prithvi}.
However, the use of such tailored encoders comes at a cost. When connecting such an encoder to a pretrained VLM, one gives up the alignment between the language model and its original vision encoder, which was optimized with web-scale image–text data. A new encoder has to be aligned more or less from scratch, using domain-specific instruction data that has much smaller volume, in the case of EO, at most a few million instructions.

When taking into account the alignment problem, our seemingly simplistic re-projection stands for the opposite trade-off and starts to make more sense. Feeding additional modalities in the form of pseudo-RGB images discards information about their physical characteristics, but in return ensures that they remain within the model's pretrained input distribution. As a consequence, fine-tuning only needs to adapt to the application domain, but not learn an entire new representation.
The present paper can be seen as an attempt to empirically investigate the trade-off between better encoding and better alignment in GeoVLMs. The underlying hypothesis is that, with today's encoders and data, \emph{the benefit of sensor-specific encodings is outweighed by the cost of re-aligning them to language}: the native encoder was aligned on web-scale image--text data, and no current Earth observation encoder or corpus comes close enough to offset that advantage. \Cref{fig:method} contrasts the two approaches.
\providecommand{\std}[1]{{\,\scriptsize\color{gray}$\pm$#1}}
\begin{table*}[t]\centering\small\setlength{\tabcolsep}{4pt}
\caption{\textbf{A few hundred labels are enough to adapt.} With 128 labelled samples, re-projection reaches 96\% of its full-data performance, and with 256 it exceeds, on average, a specialist trained on all native-band data. Qwen3-VL + LoRA on RGB-reprojected inputs, trained on $k$ samples per task; balanced accuracy (\%), mean$\pm$std over 5 seeds. \emph{\% data}: $k$ over each task's full training-set size, averaged over tasks; \emph{\% perf.}: score$_k$/score$_\text{full}$, averaged over tasks. \emph{Best Encoder Baseline}: frozen TerraMind-L classifier on native bands with all training data, the best of four specialist configurations on average (\cref{tab:fewshot_specialist}).}
\label{tab:fewshot}\vspace{3pt}
\begin{tabular*}{\textwidth}{@{\extracolsep{\fill}}l cc cc cc rr}
\toprule
 & \multicolumn{2}{c}{SAR} & \multicolumn{2}{c}{RGB} & \multicolumn{2}{c}{MS} & {\itshape \% data} & {\itshape \%perf.} \\ \cmidrule(lr){2-3}\cmidrule(lr){4-5}\cmidrule(lr){6-7}\cmidrule(lr){8-9} 
Samples $k$ & QuakeSet & Kuro Siwo & ForestNet & LCN & STARCOP & EuroSAT & \multicolumn{2}{c}{\itshape (avg.)} \\\midrule
\color{gray}0-shot (Base Model) & \color{gray}50.0\std{0.0} & \color{gray}50.0\std{0.0} & \color{gray}48.2\std{0.0} & \color{gray}58.0\std{0.0} & \color{gray}54.3\std{0.0} & \color{gray}43.3\std{0.0} & \color{gray}{\itshape 0.0} & \color{gray}{\itshape 60} \\
32-shot & 73.8\!\std{\!10.8} & 66.6\std{9.9} & 58.4\std{8.0} & 83.8\std{2.7} & 83.8\std{8.2} & 75.1\std{5.5} & {\itshape 1.4} & {\itshape 87} \\
64-shot & 82.8\std{2.1} & 68.8\std{6.2} & 63.7\std{6.3} & 84.7\std{2.7} & 91.4\std{3.5} & 77.9\std{7.5} & {\itshape 2.7} & {\itshape 92} \\
128-shot & 80.4\std{5.5} & 73.9\std{1.8} & 71.2\std{3.5} & 84.0\std{3.4} & 95.2\std{1.2} & 85.4\std{6.6} & {\itshape 5.4} & {\itshape 96} \\
256-shot & 84.4\std{0.8} & 76.5\std{1.6} & 70.9\std{4.9} & 84.0\std{3.7} & 98.1\std{0.5} & 87.6\std{6.1} & {\itshape 10.8} & {\itshape 98} \\
\midrule
Full Data & 81.5\std{3.2} & 75.6\std{1.4} & 71.4\std{3.9} & 86.2\std{1.4} & 99.1\std{0.4} & 97.7\std{0.4} & {\itshape 100.0} & {\itshape 100} \\
Best Encoder Baseline & 80.5\std{8.5} & 76.4\std{1.0} & 72.1\std{2.0} & 90.5\std{0.3} & 83.0\std{0.8} & 91.1\std{0.5} & {\itshape 100.0} & {\itshape 97} \\
\midrule\textit{Full train size} & 2266 & 4000 & 1206 & 1546 & 3169 & 18880 & & \\
\bottomrule\end{tabular*}\end{table*}

\textbf{Re-projecting sensors into RGB views.} Rather than learning a new representation, we render each non-RGB input as one or more RGB images (``views'') that the VLM is already familiar with. For multispectral data we follow Kim et al.~\citep{kim2026unlocking}, who showed that Gemini~2.5~\cite{comanici2025gemini25pushingfrontier} can exploit such renderings zero-shot: alongside the true-color RGB composite, we provide a false-color infrared composite (NIR, red, green) and pseudo-colored maps of standard spectral indices---NDVI~\citep{rouse1974monitoring,TUCKER1979127} for vegetation, NDWI~\citep{McFEETERS01051996} for open water and two NDMI~\citep{hardisky1983influence,GAO1996257,WILSON2002385} variants (NIR combined with each SWIR band) for moisture---each with a fixed value range and colormap. These indices are long established in remote sensing, and their color-mapped renderings are common in imagery a web-pretrained model may have seen. SAR is rendered as a VV, VH and VV$-$VH composite when both polarizations are available; thermal imagery and the MAG1C methane-enhancement product are rendered as single-band maps with a fixed colormap. All views of a sample are passed as separate images in one context, each with a short text description of its source bands, index and colormap, which relates what the model sees to its physical meaning~\cite{kim2026unlocking}. \Cref{appendix:recipe_indexes} lists all views and prompts. 

\textbf{Learned alternatives.} We compare re-projection with four learned ways of feeding sensor data, holding the language model, LoRA configuration and training data fixed: (i)~\emph{DINOv3-Web}, a general-purpose vision backbone; (ii)~\emph{DINOv3-Sat}, the same architecture pretrained on satellite imagery; (iii)~\emph{TerraMind}, a geospatial encoder that natively processes multispectral and SAR bands; and (iv)~\emph{early fusion}, which widens Qwen3-VL's patch embedding from three to 12 Sentinel-2 bands, keeping the pretrained RGB weights and initializing the others to zero, so that training starts from the native model. Variants (i)--(iii) replace the native encoder with a ViT-L~\cite{dosovitskiy2021an} connected through newly trained mergers; parameter budgets and training details are in \cref{appendix:large_scale_setup}. Each variant is trained in its best configuration: re-projection keeps Qwen's pre-aligned mergers frozen and adapts the encoder with LoRA (157.3M trainable parameters), while swapped encoders must train new mergers (241.2M). \Cref{appendix:neck} compares both regimes.

\subsection{Experimental Results}

\textbf{Re-projection matches or beats learned encoders (\cref{tab:main}).} On non-RGB inputs, where native-band encoders should help most, they bring no meaningful gain: re-projection is within 1.1 points of the best alternative on thermal, SAR and BigEarthNet.txt, below the typical 95\% interval of a single track (about $\pm$2 points, \cref{tab:uncertainty}), and best on EarthDial multispectral. 
Early fusion, which starts from the native model and adds raw bands only where they exist, gives a direct test: on the two EarthDial datasets where it receives more than three bands (BigEarthNet-S2 and LCZ), re-projection is ahead by 2.8 and 6.9 points, and on BigEarthNet.txt, TerraMind, early fusion and re-projection are within 1.3 points (68.9, 67.6 and 67.8). 
Replacing the native encoder, in contrast, costs skills the base model already has: on MAR20 aircraft detection, DINOv3-Sat (74.0) and TerraMind (65.8) fall below the unchanged Qwen model (83.9), while re-projection reaches 96.6.\footnote{EarthGPT contains no multispectral imagery, so early fusion reduces to the native input: the slots for the nine additional bands receive no gradients and remain at their zero initialization.} 
Overall, re-projection is best on most tracks (16/28) and has the best average rank among fine-tuned variants (2.33 vs.\ 2.64, over the 21 tracks on which all five were run). Fine-tuned models clearly outperform the zero-shot references on EarthDial and BigEarthNet.txt, except on thermal inputs, mostly because of short HIT-UAV region descriptions whose ROUGE-L scores depend on answer format (\cref{appendix:large_scale_evaluation}); on EarthGPT, the frontier models are competitive (85.0 for Claude Opus 5.5 vs.\ 87.7). 
This is the pattern our hypothesis predicts: keeping the aligned encoder thus matters more than encoding native bands. Only on BigEarthNet.txt, the corpus with the most native bands, does a sensor-specific encoder keep an edge, and it is narrow: 1.1 points on average, about the size of a single track's 95\% interval, while the same encoder falls far behind on the other corpora (66.5 vs.\ 87.7 on EarthGPT). For a sensor-specific encoder to pay off, it would have to be either trained across so many sensors and tasks that it keeps the general skills of the native encoder, or specialized on so much in-domain imagery that no RGB-aligned encoder could compete.

\textbf{A few hundred labels are sufficient to adapt (\cref{tab:fewshot}).} Because re-projection does not require re-alignment of the encoder, the same recipe enables quick adaptation when labels are scarce. With re-projection, adaptation from the base model on average reaches 96\% of its full-data balanced accuracy with 128 labelled samples (5\% of the training data), and 98\% with 256 samples. With 256 samples (11\% of the data on average), it already exceeds on average a single-task TerraMind-L specialist with a frozen encoder trained on all native-band data (83.6 vs.\ 82.3), mostly owing to STARCOP; with 128 samples, the two are on par (81.7 vs.\ 82.3). With the full training dataset, re-projection with the same, unaltered architecture and open-ended text output is ahead of the specialist on three of six tasks, within 1\,pp on two more, and behind only on LCN ($-$4.3); other specialist configurations can be found in the appendix (\cref{tab:fewshot_specialist}). The same trends hold with Gemma~4 (\cref{appendix:gemma_few}). Nothing in the model has to be learned from scratch, so adapting to a new Earth observation task takes a few hundred labels rather than a new architecture.

\begin{figure}[t]
  \centering
  \includegraphics[width=\columnwidth]{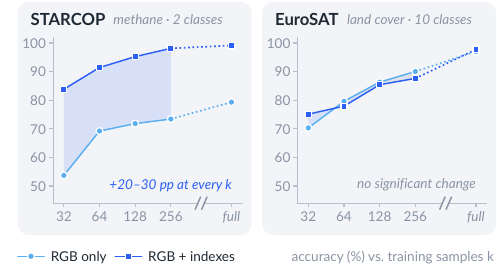}
  \caption{\textbf{Re-projected view make non-RGB information accessible.} Balanced accuracy (\%, mean over 5 seeds shared bewtween curves) of Qwen3-VL + LoRA with RGB only vs.\ RGB plus reprojected non-RGB views. \emph{STARCOP}: adding the MAG1C methane-enhancement view improves balanced accuracy by 22--30\,pp at every sample budget (all increases significant to$p=0.06$ or less). With MAG1C, 32 samples exceed RGB-only training on all 3,169 samples. \emph{EuroSAT}: pseudo-colored spectral-index views change balanced accuracy by less than 5\,pp, never significantly; RGB alone reaches 97\% with full data.} 
  \label{fig:extra_channels}
\end{figure}

\textbf{Rendered views help when RGB lacks the information (\cref{fig:extra_channels}).} On STARCOP, adding the MAG1C view raises balanced accuracy at every budget (by 20--30\,pp, significant up to 256 samples), and 32 samples with MAG1C exceed RGB-only training on all 3,169 samples; in EarthDial instruction tuning, it adds 17.6 points (\cref{tab:transfer_full}). On land-cover benchmarks, by contrast, the views add little once the model is adapted. On EuroSAT, where RGB alone reaches 97\%, they change balanced accuracy by $-2.3$ to $+4.8$ points across budgets, never significantly. On the large scale experiment side, re-projection and RGB only score the same on BigEarthNet.txt (67.8 on average, within 0.4 points on every track) and on EarthDial's BigEarthNet-S2 track (80.3 for both). This control shows that the STARCOP gain comes from information in the MAG1C view, not from additional image tokens derived from the same content (in the logic of chain-of-thought models). It also agrees with the ablation of ~\citet{kim2026unlocking}: with a plain prompt, the views raise zero-shot Gemini~2.5 from 0.410 to 0.479 F1 on BigEarthNet, but with chain-of-thought prompting RGB alone already reaches 0.529 and all views add only 0.005. In these benchmarks, the views thus appear to compensate for a weak use of the RGB image rather than add new information, and the gap closes once the model reasons over the task or is trained on it. Because they multiply the input length (about 1{,}700 instead of 360 tokens per EarthDial sample), they are best used selectively, for products such as MAG1C, rather than by default for standard land-cover indices. These experiments raise a broader reflection about how geospatial VLMs are benchmarked: several widely used benchmarks can be solved almost entirely from RGB, so they cannot reveal whether a model uses the rest of the spectrum. Benchmarks should therefore emphasize tasks like STARCOP, where collapsing the input to RGB fails and spectral information gives a real advantage over a generalist VLM.

\section{Do Adapters Transfer?}
\label{sec:contrib_2}

\Cref{sec:contrib_1} trained one adapter per corpus with millions of instructions. \emph{Do these adapters transfer beyond the corpus they were trained on, and if not, can they still be put to use?} We conduct analyses to study the transferability of the pretrained adapters.
Because all adapters share the same unmodified base model, they are cheap to reuse: they can be applied to a new dataset as is, or serve as the initialization for few-shot training on a new task. We study both, for million-sample corpus adapters and for small adapters trained on a single task and sensor.

\subsection{Experimental Setup}

\textbf{Reusing adapters.} We evaluate three ways of reusing an adapter on a target it was not trained for. (i)~\emph{Zero-shot}: for each adapter and each input representation, we apply the adapter trained on one corpus to the two other corpora's benchmark suites (\cref{fig:radar,tab:transfer}) and to the six downstream tasks of \cref{sec:contrib_1}. (ii)~\emph{Warm start}: for each downstream task, we use the adapter trained on a specific corpus as initialization instead of the base model (with the same $k$, random seeds, sample draws and protocol as the cold-start runs). The initial adapter is chosen per task as the one with the best zero-shot balanced accuracy on the validation split; test scores never influence this choice (\cref{tab:zeroshot_select}). (iii)~\emph{Related-skill transfer}: in a controlled experiment on ship imagery (\cref{sec:transfer_axes}), we reuse small adapters trained on one task and one sensor for a target that shares either the task or the sensor, both as is and as an initialization; merging two such adapters is explored in \cref{appendix:merge}. All three variants are possible only if different adapters share the same base model and the same input representation. At deployment, serving systems like vLLM~\citep{kwon2023efficient} or SGLang~\citep{zheng2024sglangefficientexecutionstructured} can host multiple adapters together with a single copy of the base model, so a library of task- and sensor-specific adapters causes a negligible overhead compared to a single one or to the base model alone.
\begin{table}[b]\centering\small\setlength{\tabcolsep}{2.5pt}
\caption{\textbf{Per-corpus adapters do not transfer.} Outside its training corpus, every adapter scores below both frontier models and below the unadapted base model (except from EarthDial to EarthGPT). Mean of one primary metric per track over each evaluation suite, using only tracks whose source data appears in no other training corpus (ED: EarthDial, 12 of 17; EGPT: EarthGPT, 4 of 7, CIDEr excluded). Legend: \colorbox{indom}{in-domain}; \textbf{best} / \underline{2\textsuperscript{nd}-best} per column. All encoders and per-track results in \cref{tab:transfer_full}.}
\label{tab:transfer}\vspace{3pt}
\begin{tabular*}{\columnwidth}{@{\extracolsep{\fill}}ll ccc@{}}\toprule
Model & Train & ED & EGPT & BEN.txt \\\midrule
Qwen3-VL (base)& -- &  35.5 & 55.9 & 26.8 \\
GPT-6 Astra & -- & 44.4 & 85.5 & 36.7 \\
Claude Opus 5.5 & -- & \underline{48.5} & \underline{86.5} & \underline{41.5} \\
\midrule
Re-projection & EarthDial & \cellcolor{indom}\textbf{78.1} & 60.8 & 20.0 \\
Re-projection & EarthGPT & 25.4 & \cellcolor{indom}\textbf{86.7} & 22.1 \\
Re-projection & BEN.txt & 16.4 & 19.5 & \cellcolor{indom}\textbf{67.8} \\
\bottomrule
\end{tabular*}\end{table}

\textbf{Overlap between training and test data.} Public geospatial corpora draw on a shared pool of source datasets, so some evaluation sets overlap with other corpora's training data; we keep such cases rather than discard them, since reusing adapters trained on overlapping public data is the realistic setting. Cross-corpus means use only tracks whose source data appears in no other training corpus, and warm starts separate downstream tasks unseen by the initial adapter (\emph{transfer}) from those it has seen (\emph{seen}; details and per-dataset results in \cref{appendix:full_results,tab:transfer_full}).

\subsection{Domain Transfer and Warm-start}

\textbf{Million-sample adapters are specialists of their own corpus (\cref{fig:radar,tab:transfer}).} Outside its training corpus, every adapter scores below the zero-shot frontier models, in every direction and for every input representation. Nearly all also fall below the unadapted base model: adapters trained on BigEarthNet.txt reach 13.2--16.4 on EarthDial (base 35.5) and 16.8--19.5 on EarthGPT (base 55.9), adapters trained on EarthGPT reach 14.8--25.4 on EarthDial, and no adapter improves over the base model on BigEarthNet.txt (18.4--22.1 vs.\ 26.8). The only exception is EarthDial to EarthGPT, where re-projection (60.8) exceeds the base model (55.9).
The input representation matters less here than the corpus, although re-projection transfers best in five of the six directions (\cref{tab:transfer_full}). The same holds on the downstream tasks (\cref{tab:zeroshot_select}): on the four transfer tasks, corpus-trained adapters are often near or below chance zero-shot. The obstacle is thus not the encoder but the corpora themselves. Each covers a narrow set of sensors, tasks and answer formats, and even several million instructions are neither large nor diverse enough to yield a single adapter that works across Earth observation. Progress toward such a generalist will need training corpora that span modalities, tasks and output formats more broadly, and benchmarks that test models across all of them, rather than rewarding a fit to one corpus.

\begin{figure}[t]
  \centering
  \includegraphics[width=\columnwidth]{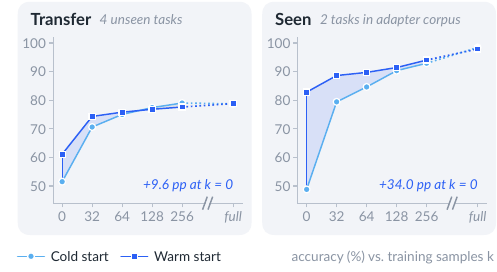}
  \caption{\textbf{Warm starts help most when labels are scarcest.} Mean balanced accuracy (\%) when few-shot training starts from the base model (\emph{Cold}) or from the corpus-trained re-projection adapter chosen by zero-shot validation score (\emph{Warm}). \emph{Transfer}: QuakeSet, Kuro Siwo, ForestNet, LCN, absent from the initial adapter's training corpus. \emph{Seen}: STARCOP and EuroSAT, part of it (EarthDial and EarthGPT, respectively). $k{=}0$: zero-shot. Per-task results and significance in \cref{tab:fewshot_warm}.}
  \label{fig:warm_start}
\end{figure}

\textbf{Warm starts help most when labels are scarce (\cref{fig:warm_start}).} An adapter that fails zero-shot can still be a useful starting point. On the four transfer tasks, starting from a corpus-trained adapter raises mean balanced accuracy by 9.6\,points before any training and by 3.7\,points at 32 samples; as more labels become available, the two starts converge, and the warm start never costs more than 1.4\,points. On the two seen tasks, where the initial adapter has already been trained on the task, the benefit is larger and lasts longer: $+34.0$\,points zero-shot, $+9.2$ and $+5.1$ at 32 and 64 samples, and still $+1.1$ at 256. We report them separately because they are neither full transfer nor a repeat of the training task: EarthGPT contains EuroSAT only as RGB images, and both corpora pose the tasks in their own formats (per-task results in \cref{tab:fewshot_warm}). A related adapter is thus a good substitute for missing labels, and a cheap one to try, since it costs little once labels are abundant.

\begin{figure}[b]
  \centering
  \includegraphics[width=\columnwidth]{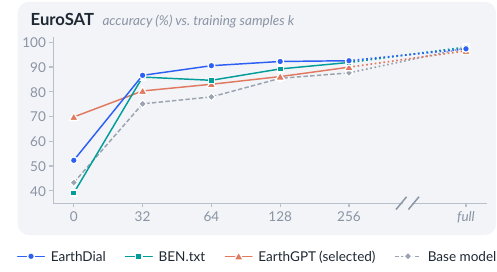}
  \caption{\textbf{A poor zero-shot score does not make a poor starting point.} EuroSAT balanced accuracy when fine-tuning starts from each adapter or from the base model ($k{=}0$: zero-shot). EarthGPT, selected for its zero-shot validation score, ends third; EarthDial and BEN.txt are better starting points at every budget. Full results in \cref{tab:warm_selection}.}
  \label{fig:warm_selection}
\end{figure}

\textbf{Zero-shot score is a weak guide to the best initialization (\cref{fig:warm_selection}).} On EuroSAT, the validation rule picks the EarthGPT adapter, whose training data contains the task, albeit as RGB only. Yet the EarthDial adapter, second zero-shot, is the better starting point at every budget, by 6--8\,points at 32--128 samples, and the BigEarthNet.txt adapter, last zero-shot, is also ahead of the selected one. A likely reason is that both were trained on far more Sentinel-2 imagery presented as the same rendered views that EuroSAT uses here, and thus learned stronger features for this input distribution: what an adapter has learned to see appears to matter more than whether it has seen the task's labels. All three warm starts stay ahead of training from the base model up to 256 samples. Which adapter is used therefore matters, but its zero-shot score says little about how useful it is as an initialization.

\subsection{Task or Sensor: What Can Be Transferred?}
\label{sec:transfer_axes}

\begin{figure}[t]
  \centering
  \includegraphics[width=\columnwidth]{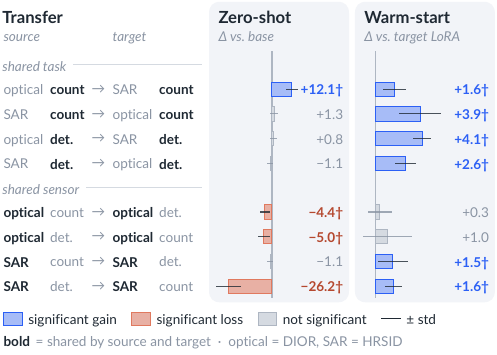}
  \caption{\textbf{Single-skill LoRAs rarely transfer as is, but are good initializations for related skills, especially ones that share the task.} A LoRA trained on one task and sensor is reused on a target that shares only its task (top) or only its sensor (bottom; shared attribute in bold). \emph{Zero-shot}: applied as is, it rarely helps and often hurts. \emph{Warm-start}: as an initialization for 128-sample fine-tuning, it helps in 6 of 8 cases, and in all 4 that share the task. $\Delta$ vs.\ base (zero-shot) and vs.\ a target-only LoRA (warm-start); mean$\pm$std over 5 seeds; $^\dagger$: $p<0.05$ (Welch).}
  \label{fig:transfer_axes}
\end{figure}

Our corpus adapters differ along many axes at once. To isolate what can be transferred, we run a controlled experiment on ship imagery across two tasks (counting and bounding-box detection) and two sensors (optical scenes from DIOR~\cite{dior}, restricted to the ship class, and SAR scenes from HRSID~\citep{hrsid}). For each task--sensor pair, we reuse an adapter trained on a pair that shares either the task or the sensor, applied as is or fine-tuned on 128 labelled samples (\cref{fig:transfer_axes}).

\textbf{Related adapters are good starting points, especially when they share the task.} As an initialization, a related adapter improves significantly over training from scratch in six of eight cases: in all four that share the task ($+1.6$ to $+4.1$ points), and in both SAR cases that share only the sensor ($+1.5$, $+1.6$). Applied as is, sharing the task is already enough to transfer, most clearly from optical to SAR counting ($+12.1$), whereas an adapter that shares only the sensor tends to answer in the format of its own task and hurts. An intuitive reading is that an adapter stores both what to output and how to see. The output part transfers directly across sensors, while 128 labels are enough to relearn it, after which the visual adaptation of a same-sensor adapter becomes useful, mainly for SAR, which is far from the base model's pretraining data; on optical imagery, where the base model already sees well, it adds little ($+0.3$, $+1.0$). This matches the EuroSAT result above, where adapters that learned to see Sentinel-2 views were better starting points than the one that had seen the task. That same-sensor adapters do not help everywhere also argues against a purely regularizing effect of starting from any adapter. Merging a task and a sensor adapter before fine-tuning is on par with or slightly ahead of the best single-source warm start on the target, while retaining more of the source skills; the gains are small, and we report them in \cref{appendix:merge}.

\section{Related Work}
\label{sec:related}

\textbf{Geospatial Vision-Language Models.} Following early remote sensing captioning, VQA, and contrastive models~\citep{lu2017exploring,lobry2020rsvqa,liu2024remoteclip} and visual instruction tuning~\citep{liu2023visual}, geospatial VLMs typically adapt the visual front-end and rely on multi-stage training~\citep{kuckreja2024geochat,zhang2024earthgpt,soni2025earthdial,luo2024skysensegpt,muhtar2024lhrs,irvin2025teochat,shabbir2025geopixel,shu2025earthmind,ge2025rsteller}, for example with dual frozen backbones in EarthGPT~\citep{zhang2024earthgpt} or grouped-band fusion in EarthDial~\citep{soni2025earthdial}. Because encoders, corpora, and recipes change together, design effects are confounded, and specialized models often trail generalists out of domain~\citep{herzog2026bigearthnet}. We hold everything except how sensor data enters the model fixed, across three corpora.

\textbf{Geospatial foundation models.} Self-supervised and multimodal EO backbones learn representations from satellite imagery, typically including multispectral and SAR bands~\citep{manas2021seasonal,cong2022satmae,reed2023scale,jakubik2023foundation,szwarcman2025prithvi,fuller2023croma,xiong2024neural,jakubik2025terramind,simeoni2025dinov3}. Plugging them into a VLM replaces a well-aligned vision encoder by one that must still be re-aligned, with far less data \cite{herzog2026bigearthnet, shu2025earthmind}. Unfortunately, inconsistent protocols obscure progress: an audit of 152 papers finds 46 cases of large score differences exceeding 10 pp, for the same model, benchmark, and protocol~\citep{corley2026no}. We compare foundation models under a fixed protocol, as encoders of a VLM.

\textbf{Non-RGB inputs for RGB models.} Rendering non-RGB modalities as three-channel images to reuse RGB-pretrained backbones has long precedent in RGB-D vision~\citep{gupta2014learning,eitel2015multimodal}, and the spectral indices we render are long established in remote sensing~\citep{rouse1974monitoring,TUCKER1979127,McFEETERS01051996,GAO1996257}. Kim et al.~\citep{kim2026unlocking} show that Gemini~2.5 exploits false-color composites and pseudo-colored index maps zero-shot, though gains over RGB shrink with step-by-step reasoning. We test whether this representation holds under large-scale fine-tuning and few-shot adaptation against native-band encoders.

\textbf{VLM design studies.} Several studies examine connector design, encoder fine-tuning, and multi-layer visual injection~\citep{li2023blip,liu2024improved,karamcheti24a,chen2024sharegpt4v,shi2025eagle,mckinzie2024mm1,laurenccon2024matters,3737916.3740687,meng2024deepstack}. Prismatic~\citep{karamcheti24a} finds that fine-tuning the vision backbone degrades performance, whereas ShareGPT4V~\citep{chen2024sharegpt4v} and Eagle~\citep{shi2025eagle} report gains from adapting it with high-quality data, or after a dedicated alignment stage. We provide the geospatial counterpart, focusing on how sensor modalities are ingested.

\textbf{Reusing and merging adapters.} LoRA~\citep{hu2022lora} enables cheap adaptation while retaining more of the base model's abilities than full fine-tuning~\citep{biderman2024lora}. Because adapters on top of a shared base model are interchangeable, prior work merges fine-tuned weights or adapters across tasks~\citep{wortsman2022model,ilharco2023editing,yadav2023tiesmerging,huang2023lorahub,vaina2026mashup}, although for language models~\citet{liu2026appealrealityrecyclingloras} report only limited gains over training a new LoRA. We study adapter reuse in Earth observation, across both tasks and sensors.

\section{Conclusion}
\label{sec:conclusion}
Earth observation comes \emph{almost} naturally to an off-the-shelf VLM. When shown sensor data appropriately reformatted as RGB views, generalist VLMs match or even outperform learned encoders across three popular training corpora and 28 evaluation tracks, with fewer trainable parameters. Moreover, with the same LoRA recipe the unchanged VLM matches specialist encoder baselines trained on six downstream tasks, and reaches 96\% of its full-data performance with 128 labels. What still does not come naturally is transfer: million-sample adapters remain specialists of their own corpus, though they are useful initializations for related tasks and sensors.
Based on these results, we encourage the community to measure new geospatial encoders and architectural changes against this simple, often overlooked baseline. We also argue that the field would gain more from broader training corpora and benchmarks than from new architectures.

\textbf{Limitations.} Each large-scale configuration is a single training run, and the undisclosed pretraining data of the models we use may include some public test sets. Re-projection is lossy by design, discarding absolute radiometry. Learned encoders are tested in one setup, frozen with a newly trained connector; a dedicated alignment stage or a dual-tower design could narrow the gap, at the cost of more data or compute. \Cref{appendix:limitations_full} discusses these and further limitations.

\section*{LLM Usage Statement} The authors used large language models (i)~as writing assistants to edit and iteratively revise the text of the manuscript, and (ii)~to help generate figures and visualizations from the experimental results. All experiments, analyses and conclusions are the authors' own. The authors checked all LLM-assisted content and take full responsibility for it.
{
    \small
    \bibliographystyle{ieeenat_fullname}
    \bibliography{main}
}

\clearpage
\setcounter{page}{1}
\appendix
\maketitlesupplementary

\section{Appendix}

\noindent The supplementary material is organized as follows:
\begin{itemize}
    \item \textbf{Re-projection recipe}: every rendered view, its value range and colormap, the prompt that describes the views, and example inputs (\cref{appendix:recipe_indexes}).
    \item \textbf{Large-scale experiments}: training setup and design rationale (\cref{appendix:large_scale_setup}); evaluation protocol, metrics and uncertainty (\cref{appendix:large_scale_evaluation}); full per-track results and corpus overlap (\cref{appendix:full_results}); modeling discussion (\cref{appendix:neck}); and RGB-only versus rendered views (\cref{appendix:rgb_vs_views}).
    \item \textbf{Few-shot experiments}: training setup (\cref{appendix:fewshot_setup}) and evaluation protocol (\cref{appendix:fewshot_evaluation}); adaptation with a swapped sensor encoder (\cref{appendix:tm_baselines}); specialist TerraMind classifiers baselines (\cref{appendix:tm_fss}); warm starts from corpus adapters (\cref{appendix:warm_start_zero_shot}); merging task and sensor adapters (\cref{appendix:merge}); and a second base model, Gemma~4 (\cref{appendix:gemma_few}).
    \item \textbf{Limitations}: statistical scope, pretraining exposure, information loss of the rendered views, the baseline setups, breadth of the experiments, and evaluation caveats (\cref{appendix:limitations_full}).
\end{itemize}

\subsection{Re-projection Recipe}
\label{appendix:recipe_indexes}

\begin{figure*}[!tp]
  \centering
  \includegraphics[width=\textwidth,height=0.90\textheight,keepaspectratio]{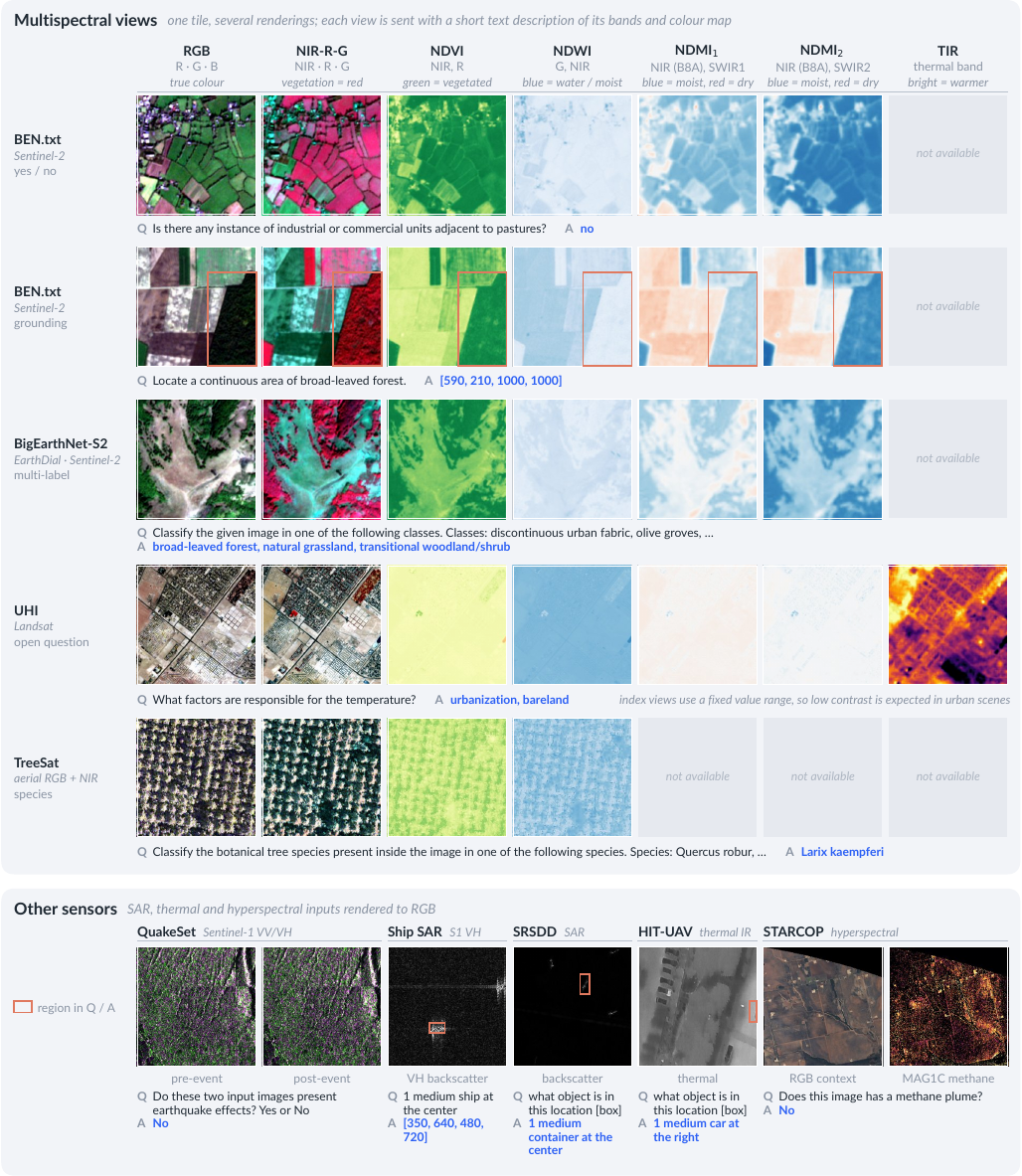}
  \caption{\textbf{Examples of RGB-reprojected inputs}, rendered exactly as passed to the VLM. \emph{Top:} multispectral tiles as co-registered views (true color, false color, NDVI, NDWI, two NDMI variants, and TIR where available), each sent with a short text description of its bands and colormap (column headers; Sentinel-2 band names). Gray cells: view not available for that sensor. \emph{Bottom:} SAR, thermal and hyperspectral inputs. Q/A: question and reference answer. Boxes are drawn in relative coordinates (0--1000), slightly enlarged for SRSDD and HIT-UAV.}
  \label{fig:appendix_views}
\end{figure*}

\Cref{tab:views} lists every rendered view, and \cref{fig:appendix_views} shows examples. All views of a record are passed as separate images in one user turn, the true-color image first, followed by a single text block that lists them in order (``Image~$i$: \ldots''), naming each view and, where useful, its source bands and color meaning (\cref{fig:views_prompt}). True- and false-color composites stretch each band linearly between its 2nd and 98th percentile within the image and map it to $[0,255]$; index maps are clipped to the fixed range $[-1,1]$ and mapped linearly onto a colormap; single-band products (thermal, MAG1C) use the same percentile stretch with a fixed colormap. Training and evaluation use the same rendering code.

\begin{table}[b]\centering\footnotesize\setlength{\tabcolsep}{3pt}
\caption{\textbf{Rendered views.} Bands use Sentinel-2 names; $\rho_b$: reflectance of band $b$; p2--p98: linear stretch between the 2nd and 98th percentile of the image, per band. Landsat-8 (UHI) uses B05 as NIR and B06/B07 as SWIR; TreeSat uses its NIR band. Colormaps are matplotlib's.}
\label{tab:views}\vspace{3pt}
\begin{tabular*}{\columnwidth}{@{}lll@{}}\toprule
View & Definition & Rendering \\\midrule
True color & B04, B03, B02 & RGB, p2--p98 \\
False color & B08, B04, B03 & RGB, p2--p98 \\
NDVI & $(\rho_{08}-\rho_{04})/(\rho_{08}+\rho_{04})$ & $[-1,1]$, RdYlGn \\
NDWI & $(\rho_{03}-\rho_{08})/(\rho_{03}+\rho_{08})$ & $[-1,1]$, Blues \\
NDMI$_1$ & $(\rho_{8A}-\rho_{11})/(\rho_{8A}+\rho_{11})$ & $[-1,1]$, RdBu \\
NDMI$_2$ & $(\rho_{8A}-\rho_{12})/(\rho_{8A}+\rho_{12})$ & $[-1,1]$, RdBu \\
Thermal & Landsat-8 B10 & p2--p98, inferno \\
MAG1C & methane enhancement (STARCOP) & p2--p98, inferno \\\bottomrule
\end{tabular*}\end{table}

Sentinel-2 records (\eg BigEarthNet, LCZ) yield six images; TreeSat RGBI yields four (true color, false color, NDVI, NDWI), UHI Landsat seven, and STARCOP two (the dataset's RGB plume-context image and MAG1C). SAR records carry no optical bands and receive no spectral-index views: single-polarization sources (SATLAS-S1, SAR-Ship, SRSDD) are 8-bit VH images replicated to three gray channels, and QuakeSet pre- and post-event acquisitions are rendered as R\,=\,VV, G\,=\,VH, B\,=\,VV$-$VH (difference of linear $\sigma^0$; p2--p98 per channel).

\begin{figure}[t]\centering
\scriptsize
\begin{verbatim}
You are given 6 co-registered renderings of the same
Earth-observation tile. They are alternative views of
one acquisition, not a time sequence, in this exact
order:

Image 1: RGB true-colour image (B04/B03/B02).
Image 2: False-colour infrared composite (B08/B04/B03);
         healthy vegetation appears bright red.
Image 3: NDVI vegetation index (green = dense
         vegetation; red/brown = little vegetation).
Image 4: NDWI water index (blue = open water or high
         moisture; white = dry surfaces).
Image 5: NDMI-1 moisture index from B8A/B11
         (blue = moist; red = dry).
Image 6: NDMI-2 moisture index from B8A/B12
         (blue = moist; red = dry).
Use the image(s) to answer the following question:

<question>
\end{verbatim}
\vspace{-6pt}
\caption{\textbf{View description for a Sentinel-2 record}, placed after the six images and before the benchmark question (line breaks added for display).}
\label{fig:views_prompt}
\end{figure}

\subsection{Large Scale Training Setup}
\label{appendix:large_scale_setup}

\paragraph{One controlled experiment.} Every configuration starts from Qwen3-VL-4B-Instruct~\citep{bai2025qwen3} and is fine-tuned separately on each of three corpora: BigEarthNet.txt (BEN)~\citep{herzog2026bigearthnet}, EarthDial~\citep{soni2025earthdial} and the EarthGPT corpus~\citep{zhang2024earthgpt}. Within a corpus, all variants share the same training records, record order, prompts, answers, optimizer, schedule, batch size and number of steps; only the visual front-end changes.

\paragraph{Training data.} Each corpus has one membership list, built once and shared by every variant. A record is dropped if its tokenized sequence exceeds the context limit for \emph{any} variant, so no variant trains on records another variant never sees. The resulting training sets contain 4{,}674{,}281 records for BEN, 4{,}078{,}346 for EarthDial and 974{,}684 for EarthGPT (on EarthGPT, 1{,}788 records exceeded the 4{,}096-token limit). For EarthDial we use the released Stage~2 data and the optical and SAR sources of Stage~3.

\paragraph{Visual front-ends.}
All variants feed four feature levels into the language model, following Qwen3-VL's DeepStack design~\citep{meng2024deepstack,bai2025qwen3}: the final level replaces the image embeddings and three intermediate levels feed the DeepStack inputs. Each level passes through its own copy of Qwen's 2$\times$2 patch merger (four mergers, no sharing across levels). Images use 49 visual tokens on BEN ($224\times224$) and 196 on EarthDial and EarthGPT ($448\times448$).
\begin{itemize}
    \item \emph{Re-projection} keeps Qwen's vision encoder and its pretrained mergers and receives the true-color image plus the rendered views of \cref{appendix:recipe_indexes}.
    \item \emph{RGB only} uses the same encoder and mergers, but only the true-color image (or the single rendering of a SAR or thermal source); it serves as the control for the rendered views (\cref{appendix:rgb_vs_views}, \cref{tab:rgb_vs_views}).
    \item \emph{Early fusion} keeps Qwen's encoder and widens its patch embedding from 3 to 12 Sentinel-2 bands. The B04/B03/B02 slots are initialized with the pretrained RGB kernels and the other nine with zeros, and the full embedding is trained. Native Sentinel-2 records (BEN, BigEarthNet-S2, LCZ) are z-scored per band with TerraMind's S2L2A statistics; bands a source lacks (B01 and B09 for LCZ) are set to 0 after normalization. All other images are z-scored and placed in the RGB slots.
    \item \emph{DINOv3-Web} and \emph{DINOv3-Sat}~\citep{simeoni2025dinov3} replace Qwen's encoder with a frozen ViT-L/16 pretrained on LVD-1689M or SAT-493M, each with its own normalization. Features are tapped at blocks 6, 12, 18 and 24 (residual stream before the final norm) and pass through freshly initialized copies of Qwen's mergers.
    \item \emph{TerraMind}~\citep{jakubik2025terramind} uses the same taps and mergers with a frozen TerraMind-1.0-large encoder. Inputs go to its modality-specific embeddings: all available Sentinel-2 L2A bands for BEN, BigEarthNet-S2 and LCZ (missing bands masked to 0); S1GRD VV/VH in decibels for QuakeSet; and the RGB embedding for everything else.
\end{itemize}
DINOv3 and TerraMind take $224\times224$ inputs. On EarthDial and EarthGPT, the $448\times448$ image is therefore split into a 2$\times$2 grid of tiles, and the four $14\times14$ patch grids are stitched into one $28\times28$ grid before merging, which gives the same 196 tokens and spatial layout as Qwen's encoder. Native-band inputs exist only where the raw data exist: STARCOP, TreeSat and UHI are not Sentinel-2 products, and the SAR-Ship, SRSDD and SATLAS-S1 releases contain only 8-bit renderings. For these sources, TerraMind and early fusion receive the RGB view or the single rendering, as every other single-image variant does.

\paragraph{Trainable parameters: two regimes.}
Every variant trains a rank-64 LoRA~\citep{hu2022lora} ($\alpha{=}128$, no dropout) on every attention and MLP projection of the language model (132.1M parameters). The visual side is trained in one of two regimes.
\begin{itemize}
    \item \emph{Trained neck.} The four mergers are trained as full-rank weights (109.1M) and the vision encoder is frozen, for 241.2M trainable parameters. This is the only regime available to DINOv3 and TerraMind, whose mergers are newly initialized and must be learned.
    \item \emph{Frozen neck + vision LoRA} (variants that keep Qwen's encoder: re-projection, RGB only and early fusion). These variants can reuse the mergers that were aligned with Qwen's encoder during its own training, so we keep them frozen and instead adapt the encoder with a rank-64 LoRA ($\alpha{=}128$) on every attention and MLP projection of its 24 blocks (25.2M), for 157.3M trainable parameters (163.6M for early fusion, which also trains its 12-channel patch embedding, 6.3M). Because LoRA's $B$ matrices are initialized at zero~\citep{hu2022lora}, training starts exactly from the pretrained Qwen3-VL.
\end{itemize}

\paragraph{Design rationale.} All variants are trained in a single stage, which Prismatic~\citep{karamcheti24a} finds to match the two-stage recipe of LLaVA-1.5~\citep{liu2024improved}; each of our corpora is also larger than the 558K pairs LLaVA-1.5 uses to align a new encoder. Swapped encoders stay frozen because adapting a vision backbone through a randomly initialized connector degrades its pretrained features~\citep{karamcheti24a}; approaches that do adapt the encoder first align the connector in a dedicated stage~\citep{chen2024sharegpt4v,shi2025eagle}, which we discuss as a limitation (\cref{appendix:limitations_full}). For variants that keep Qwen's encoder, a pre-aligned connector already exists, so freezing it and adapting the encoder with a zero-initialized LoRA keeps the pretrained alignment intact at the start of training, and LoRA is known to retain more of the base model's abilities than full fine-tuning~\citep{biderman2024lora}. Each variant is therefore reported in the strongest regime available to it (\cref{tab:main}); \cref{appendix:neck} compares both regimes for re-projection.

\paragraph{Optimization.}
All runs use fp32 AdamW with a learning rate of $2\times10^{-4}$ for every parameter group, 3\% linear warm-up, linear decay, weight decay $10^{-3}$, gradient clipping at 1.0, and one epoch. The loss is the sum of the assistant-token negative log-likelihoods over the complete optimizer step (all micro-batches and GPUs), divided by the global number of supervised tokens. The update is therefore independent of how the batch is split. Effective batch sizes are 1{,}024 (BEN), 256 (EarthDial) and 512 (EarthGPT), giving 4{,}564, 15{,}931 and 1{,}903 steps. Context limits are 2{,}048 tokens (BEN, EarthDial) and 4{,}096 (EarthGPT). Training runs in bf16 autocast with gradient checkpointing on eight A100-80GB GPUs.

On EarthDial, sequence lengths are bimodal: most records are $\approx$360 tokens long, while each six-view spectral record has $\approx$1{,}700 tokens. Hence, micro-batches assembled randomly would contain 57\% padding values. We therefore sort the 256 records of each step by length before splitting them into micro-batches and GPUs. Each step contains exactly the same records as without sorting, so the update is unchanged; but padding drops to 3\%, halving the training time. The whole training ablation took $\approx$4{,}000 GPU hours.

\subsection{Large Scale Evaluation Protocol}
\label{appendix:large_scale_evaluation}

\begin{table}[t]\centering\footnotesize\setlength{\tabcolsep}{3pt}
\caption{\textbf{Evaluation tracks.} Task, primary metric and number of test samples per track (cap 2{,}000). $^\dagger$Any-hit precision, as in EarthDial's released code. $^\ddagger$Aircraft localization, subtype ignored.}
\label{tab:eval_tracks}\vspace{3pt}
\begin{tabular*}{\columnwidth}{@{\extracolsep{\fill}}lllr@{}}\toprule
Track & Task & Metric & $N$ \\\midrule
\multicolumn{4}{@{}l}{\emph{BigEarthNet.txt}~\citep{herzog2026bigearthnet}} \\
Binary & yes/no & Acc. & 2{,}000 \\
MCQ & multiple choice & Acc. & 2{,}000 \\
Boxes & detection & mIoU & 1{,}582 \\
Captioning & caption & BLEU-4 & 970 \\\midrule
\multicolumn{4}{@{}l}{\emph{EarthDial}~\citep{soni2025earthdial}} \\
fMoW~\citep{christie2018functional} & temporal class. & Acc. & 2{,}000 \\
LEVIR-CC~\citep{wang2025change} & change caption & ROUGE-L & 1{,}333 \\
Dubai-CC~\citep{chang2023changes} & change caption & ROUGE-L & 50 \\
RSICD~\citep{hu2025rsgpt} & caption & ROUGE-L & 1{,}091 \\
UCM~\citep{lu2017exploring} & caption & ROUGE-L & 210 \\
HIT-UAV grounding~\citep{suo2023hit} & boxes + text & P@0.5$^\dagger$ & 290 \\
HIT-UAV region~\citep{suo2023hit} & region caption & ROUGE-L & 423 \\
QuakeSet~\citep{Rege_Cambrin_2024} & SAR yes/no & Acc. & 511 \\
SAR-Ship detection~\citep{sar_ship} & detection & P@0.5$^\dagger$ & 411 \\
SAR-Ship region~\citep{sar_ship} & region caption & ROUGE-L & 682 \\
SRSDD region~\citep{SRSDD} & region caption & ROUGE-L & 156 \\
BigEarthNet-S2~\citep{sumbul2019bigearthnet} & multi-label & micro-F1 & 2{,}000 \\
LCZ~\citep{lcz} & classification & Acc. & 2{,}000 \\
TreeSat~\citep{treesat} & classification & Acc. & 2{,}000 \\
STARCOP~\citep{starcop} & yes/no & Acc. & 342 \\
UHI temperature & 3-class & Acc. & 216 \\
UHI factors & free text & ROUGE-L & 216 \\\midrule
\multicolumn{4}{@{}l}{\emph{EarthGPT}~\citep{zhang2024earthgpt}} \\
NWPU-RESISC45~\citep{cheng2017remote} & classification & Acc. & 2{,}000 \\
CLRS~\citep{clrs} & classification & Acc. & 2{,}000 \\
RSVQA-HR~\citep{lobry2020rsvqa} & VQA & Acc. & 2{,}000 \\
NWPU-Captions~\citep{nwpu_cap} & caption (5 refs) & CIDEr-D & 2{,}000 \\
DIOR-RSVG~\citep{zhan2023rsvg} & single box & Pr@0.5 & 353 \\
MAR20 HBB~\citep{mar_20} & detection & F1@0.5$^\ddagger$ & 2{,}000 \\
MAR20 OBB~\citep{mar_20} & oriented det. & F1@0.5$^\ddagger$ & 2{,}000 \\\midrule
\textbf{Total} & 28 tracks & & \textbf{32{,}836} \\\bottomrule
\end{tabular*}\end{table}

\paragraph{Benchmarks and selection.}
We evaluate on the test suites of the three corpora, scored as 28 tracks (\cref{tab:eval_tracks}): four BigEarthNet.txt tasks, eleven EarthDial tracks over RGB, thermal and SAR imagery, six EarthDial multispectral tracks, and seven EarthGPT tracks. The EarthDial multispectral suite is rebuilt from the raw releases; its UHI tiles carry two questions, the temperature class and the released free-text ``factors'' question. For each track we keep at most 2{,}000 samples, chosen by ranking a SHA-256 hash of the seed and the record identifier, so the selection depends neither on file order nor on the models; smaller tracks are used in full, giving 32{,}836 test samples. Prompts that occur several times with different answers (EarthDial duplicates and the five NWPU-Captions references) are merged into one sample with several references. Every model, fine-tuned or zero-shot, is scored on the same frozen selection file, so all comparisons are paired.

\paragraph{Inputs.}
The evaluation reuses the training input code, so each variant sees at test time exactly the views and preprocessing it was trained with. Zero-shot models, the frontier models and the base Qwen3-VL-4B-Instruct, receive the re-projection view set (RGB and every rendering) as PNG images at the same resolution ($448\times448$; $224\times224$ on BEN).

\paragraph{Prompts.}
Fine-tuned models receive the question text of their training corpus unchanged, including its answer-format sentences (\eg ``Answer in one word or a short phrase.''). Zero-shot models receive the same question followed by a short per-track format specification, which states the expected answer form, length and style and gives one hand-written, text-only example (classification examples name no real class; detection labels come from the class list in the question). Without it, detection answers are often unparseable, since frontier models are rarely trained to output boxes in a fixed format, and captions follow a different style and length than the references.

\paragraph{Decoding.}
Fine-tuned models decode greedily with a per-task token limit derived from the test-set answer lengths: 16 for yes/no, multiple choice and VQA; 48 for single-label classification and single boxes; 64 for region descriptions; 96 for captions and free text; 160 for multi-label classification; 256 for BEN captions; 512 for grounding; and 1{,}024 (HBB) or 1{,}536 (OBB) for detection. Answers that reach the limit are scored as they are. In-domain this almost never happens; cross-corpus it sometimes does, for example when a BEN-trained model writes its 115-word caption style on RSICD. Frontier models are called through one LiteLLM endpoint with a 32{,}768-token completion limit and the reasoning effort listed in \cref{tab:frontier_cost}. Failed requests are retried up to six times and then count as wrong. Few remain out of 32{,}836 each: 65--66 per GPT-6 model (content-safety refusals returned as HTTP 400, three quarters of them on BEN tiles), 3 for Claude Opus, 1 for Claude Sonnet and none for Gemini.

\paragraph{Answer parsing.}
Every answer passes through one normalizer that removes reasoning blocks, markdown, code fences and leading phrases such as ``Answer:''.
\begin{itemize}
    \item Yes/no is read from the first sentence; an answer containing both ``yes'' and ``no'' there is invalid.
    \item Multiple choice accepts a single option letter.
    \item Single-label classification matches the class list exactly after normalization, and also accepts one unambiguous class phrase in a short answer (at most 12 words); verbose answers are not credited for mentioning the class.
    \item Multi-label classification parses class phrases; any unknown remainder marks the answer invalid.
    \item One box parser serves all suites. It accepts \texttt{bbox\_2d} and \texttt{polygon\_2d} JSON, bare coordinate lists, and 0--1 or 0--1000 coordinates, and returns \emph{all} boxes. Oriented boxes are scored on the convex hull of their corners, so corner order does not change the IoU.
\end{itemize}
Before any model is run, each reference is scored as its own prediction and must receive a perfect score.

\paragraph{Metrics.}
Each track is scored with the metric of its source benchmark (\cref{tab:eval_tracks}), reproduced from the authors' definition and checked against their released code, so our numbers can be read next to theirs.
\begin{itemize}
    \item \emph{ROUGE-L}, as in EarthDial's evaluation scripts: the \texttt{rouge\_score} F-measure with stemming after NLTK tokenization, averaged over the references of a sample and then over samples.
    \item \emph{Any-hit P@0.5}, as in EarthDial's released code: the fraction of predicted boxes whose IoU with \emph{any} ground-truth box is at least 0.5. Grounding prompts with 50 or more ground-truth boxes are excluded, as in the released code.
    \item \emph{Pr@0.5} (IoU $\geq 0.5$) for DIOR-RSVG and \emph{CIDEr-D} for NWPU-Captions, following EarthGPT; \emph{BLEU-4} (corpus BLEU of \texttt{pycocoevalcap}) and \emph{mIoU} for BEN, following BigEarthNet.txt.
\end{itemize}

\paragraph{Where we deviate from the source metric, and why.}
Three source metrics cannot be reproduced exactly, or would mislead if used alone. \Cref{tab:transfer_full} reports the reproduced metric; the protocol metrics below are released with the results.
\begin{itemize}
    \item \emph{Any-hit P@0.5 ignores missed objects and counts duplicates.} A model that predicts one easy box out of ten scores 100, and so does a model that repeats one correct box ten times. We therefore also compute one-to-one matched precision, recall and F1 at IoU 0.5 and 0.25; on the single-object SAR-Ship prompts the two precisions coincide, so the difference shows in recall. EarthDial's released code computes IoU on rotated boxes, while our training data, prepared from the same release, uses axis-aligned boxes; our IoU is axis-aligned.
    \item \emph{MAR20 AP needs confidences that generated answers do not have.} EarthGPT ranks detections with RemoteCLIP~\citep{liu2024remoteclip} scores to compute AP. We instead report aircraft-localization F1@0.5 (one-to-one matching, subtype ignored), the quantity measured by EarthGPT's comparison with detectors trained on a generic ``airplane'' class, and also compute class-aware F1, where the subtype must match. The two diverge sharply: on HBB, fine-tuned models localize aircraft well (aircraft F1 up to 96.6) but rarely name the right subtype (class-aware F1 3.6--12.2), whereas the Claude models and GPT-6 Astra reach 48--64 class-aware F1 at a similar aircraft F1 (about 97), and Gemini is low on both (32.0 aircraft, 22.4 class-aware). Where frontier models lead on MAR20, they lead on subtype recognition, not on localization.
    \item \emph{Text metrics against templated references.} BEN captions are template-generated (about 115 words), so BLEU-4 rewards reproducing the template rather than describing the image: fine-tuned BEN models reach 44.8--46.7, while every frontier model stays between 0.2 and 1.2.
\end{itemize}

\paragraph{Published numbers for reference}
\Cref{tab:reported} lists the in-domain results of RGB re-projection next to the numbers each corpus's authors report for their own model: InternVL$^*$~\citep{herzog2026bigearthnet}, EarthDial~\citep{soni2025earthdial} and EarthGPT~\citep{zhang2024earthgpt}. It is not a comparison of a new method against prior work, and the numbers are often not directly comparable: base models and recipes differ (InternVL$^*$ is a 1B per-task model, ours builds on Qwen3-VL-4B); apart from the BigEarthNet.txt benchmark split, we score at most 2{,}000 samples per track; and some metrics differ (micro-F1 instead of accuracy on BigEarthNet-S2, LEVIR-CC instead of LEVIR-MCI, aircraft F1@0.5 instead of AP@50 on MAR20, and RSVQA-HR with counting questions, which EarthGPT excludes, along with evaluating CLRS, RSVQA-HR and MAR20 zero-shot). These published results provide context for the performance of a simple baseline built on a recent generalist VLM and motivate including such baselines in future GeoVLM evaluations. Conclusions about encoder choices are based on the controlled comparisons in \cref{tab:main}.

\begin{table}[b]\centering\footnotesize\setlength{\tabcolsep}{3pt}
\caption{\textbf{Size of the test-set intervals.} Half-width (in points of the primary metric) of the 95\% bootstrap interval, averaged over all in-domain fine-tuned runs and over the tracks of each group (ED: EarthDial). \emph{Narrowest}/\emph{widest}: track with the smallest/largest mean half-width. Test sizes in \cref{tab:eval_tracks}. Intervals reflect test-set sampling only (single training runs); per-track intervals for every run are released with the results.}
\label{tab:uncertainty}\vspace{3pt}
\begin{tabular*}{\columnwidth}{@{\extracolsep{\fill}}l c c l l@{}}\toprule
Group & Tracks & $\pm$ & Narrowest & Widest \\\midrule
ED RGB & 5 & 2.2 & LEVIR 0.6 & Dubai 4.7 \\
ED TIR & 2 & 2.4 & region 1.6 & grounding 3.1 \\
ED SAR & 4 & 2.0 & Ship reg. 0.4 & Ship det. 3.1 \\
ED MS & 6 & 2.4 & BEN-S2 0.8 & UHI temp. 4.4 \\
EarthGPT & 7 & 2.3 & MAR20 HBB 1.3 & NWPU-Cap 4.4 \\
BEN & 4 & 1.5 & Caption 1.0 & Binary 1.8 \\
\midrule
All & 28 & 2.2 & Ship reg.\ 0.4 & Dubai 4.7 \\
\bottomrule\end{tabular*}\end{table}

\paragraph{Uncertainty.}
Every value comes with a 95\% percentile bootstrap interval (2{,}000 resamples of the test samples, fixed seed). Corpus-level statistics (micro-F1, detection F1 and precision from pooled counts, BLEU-4 from pooled n-gram statistics) are recomputed on each resample; CIDEr-D and ROUGE-L are means of per-sample scores; for CIDEr-D, the inverse document frequency statistics are computed once on the full track. \Cref{tab:uncertainty} summarizes the intervals. On average, a single track carries a half-width of 2.2 points, from 0.4 (SAR-Ship region) to 4.7 (Dubai-CC, $N{=}50$); group means range from 1.5 (BigEarthNet.txt) to 2.4 (EarthDial TIR and MS). These intervals cover test-set sampling only, since each fine-tuned row is a single training run with greedy decoding. Variation between training runs can be larger: RGB only and re-projection receive identical inputs on the non-spectral EarthDial tracks, yet differ by 12.5 ROUGE-L on UCM and 7.3 on HIT-UAV region descriptions. We therefore draw conclusions from consistent patterns across tracks and from average rank, not from single-track gaps.

\paragraph{Frontier Costs.} Evaluating the six frontier models on all 32{,}836 test samples cost USD~4{,}563 in API fees, from USD~39 for GPT-6 Luna to USD~3{,}054 for GPT-6 Astra (Table~\ref{tab:frontier_cost}). Cost is driven by reasoning: 87–97\% of the completion tokens are reasoning tokens, and GPT-6 Astra at \texttt{xhigh} effort produced 56M completion tokens, 4.6$\times$ as many as Claude Opus~5.5, accounting for 67\% of the total cost. By comparison, training all fine-tuned configurations took about 4{,}000 A100 GPU-hours, and evaluating a fine-tuned model requires no API calls.

\begin{table}[t]
\centering\footnotesize\setlength{\tabcolsep}{4pt}
\caption{\textbf{API cost of the frontier evaluation} on the 32{,}836 test samples. \emph{Tokens}: completion tokens, including reasoning. \emph{USD/100}: cost per 100 test samples.}
\begin{tabular*}{\columnwidth}{@{\extracolsep{\fill}}lrrr@{}}
\toprule
Model (effort) & Tokens & USD & USD/100 \\
\midrule
GPT-6 Astra (\texttt{xhigh})       & 56.0M & 3{,}054.04 & 9.30 \\
GPT-6.1 Sol (\texttt{xhigh})       & 50.0M &    552.21 & 1.68 \\
Gemini 3.1 Pro (\texttt{high})     & 15.0M &    414.55 & 1.26 \\
Claude Opus 5.5 (\texttt{xhigh})   & 12.2M &    367.95 & 1.12 \\
Claude Sonnet 5.5 (\texttt{xhigh}) & 11.7M &    135.42 & 0.41 \\
GPT-6 Luna (\texttt{xhigh})        & 73.8M &     39.23 & 0.12 \\
\midrule
Total                              & 218.7M & 4{,}563.40 & 13.90 \\
\bottomrule
\end{tabular*}

\label{tab:frontier_cost}
\end{table}

\subsection{Full Table of Results}
\label{appendix:full_results}

\Cref{tab:transfer_full} reports every adapter and zero-shot model on all 28 tracks (32{,}836 test samples). Shaded cells are in-domain and are the cells behind \cref{tab:main}; the others measure transfer to a corpus the adapter was not trained on and are summarized in \cref{tab:transfer} and \cref{fig:radar}. Each track uses the primary metric of its source benchmark (\cref{tab:eval_tracks}), so values are comparable within a column but not across columns; NWPU-Cap is CIDEr-D and can exceed 100. Fine-tuned rows are single training runs with greedy decoding, each variant in the configuration of \cref{tab:main}. EarthGPT early fusion has no row because that corpus contains no non-RGB sources. Intervals are summarized in \cref{tab:uncertainty}. RGB-only runs, the control for the rendered views (\eg the $+17.6$ points of the MAG1C view on STARCOP), are reported separately in \cref{tab:rgb_vs_views}.

\paragraph{Overlap between corpora.} Public corpora draw on a shared pool of source datasets, so some test tracks of one corpus appear in another corpus's training data. EarthGPT's training mix contains RSICD, UCM-Captions and HIT-UAV, and BigEarthNet.txt shares its images with BigEarthNet-S2; EarthDial's contains NWPU-RESISC45, DIOR-RSVG and NWPU-Captions~\citep{soni2025earthdial,zhang2024earthgpt}. We keep these tracks in \cref{tab:transfer_full} but exclude them from the clean cross-corpus means of \cref{tab:transfer}, which therefore use 12 of 17 EarthDial tracks (without RSICD, UCM, both HIT-UAV tracks and BigEarthNet-S2), 4 of 7 EarthGPT tracks (without RESISC45, DIOR-RSVG and NWPU-Cap) and all four BigEarthNet.txt tracks, which share images but not tasks with EarthDial. The split of the few-shot downstream tasks into \emph{seen} and \emph{transfer} for the warm starts is described in \cref{appendix:warm_start_zero_shot}. 

\begin{sidewaystable*}[p]\centering\scriptsize\setlength{\tabcolsep}{2pt}
\caption{\textbf{Full results.} Every corpus adapter and zero-shot model on every track, one primary metric per track (\cref{tab:eval_tracks}). Columns are grouped by benchmark (top) and input modality (second row); configurations as in \cref{tab:main}. Shaded: in-domain (for EarthDial adapters, both the EarthDial and the EarthDial-MS suites). Unshaded cells measure cross-corpus transfer; tracks whose source data appears in another corpus's training mix are listed in \cref{appendix:full_results}. Zero-shot rows in gray. \textbf{Bold}: best within a training corpus (ties all bold).}
\label{tab:transfer_full}\vspace{3pt}
\resizebox{\textwidth}{!}{\begin{tabular}{ll ccccc cc cccc cccccc ccccccc cccc}\toprule
 & & \multicolumn{17}{c}{EarthDial} & \multicolumn{7}{c}{EarthGPT} & \multicolumn{4}{c}{BEN} \\\cmidrule(lr){3-19}\cmidrule(lr){20-26}\cmidrule(lr){27-30}
 & & \multicolumn{5}{c}{RGB} & \multicolumn{2}{c}{TIR} & \multicolumn{4}{c}{SAR} & \multicolumn{6}{c}{MS} & \multicolumn{7}{c}{RGB} & \multicolumn{4}{c}{MS} \\\cmidrule(lr){3-7}\cmidrule(lr){8-9}\cmidrule(lr){10-13}\cmidrule(lr){14-19}\cmidrule(lr){20-26}\cmidrule(lr){27-30}
Train & Input & \rotatebox{75}{fMoW} & \rotatebox{75}{Dubai-CC} & \rotatebox{75}{LEVIR-CC} & \rotatebox{75}{RSICD} & \rotatebox{75}{UCM} & \rotatebox{75}{HIT-UAV grd} & \rotatebox{75}{HIT-UAV reg} & \rotatebox{75}{QuakeSet} & \rotatebox{75}{SAR-Ship det} & \rotatebox{75}{SAR-Ship reg} & \rotatebox{75}{SRSDD reg} & \rotatebox{75}{BEN-S2} & \rotatebox{75}{LCZ} & \rotatebox{75}{TreeSat} & \rotatebox{75}{STARCOP} & \rotatebox{75}{UHI temp.} & \rotatebox{75}{UHI factors} & \rotatebox{75}{RESISC45} & \rotatebox{75}{CLRS} & \rotatebox{75}{RSVQA-HR} & \rotatebox{75}{DIOR-RSVG} & \rotatebox{75}{MAR20 HBB} & \rotatebox{75}{MAR20 OBB} & \rotatebox{75}{NWPU-Cap} & \rotatebox{75}{Binary} & \rotatebox{75}{BBox} & \rotatebox{75}{Caption} & \rotatebox{75}{MCQ} \\\midrule
\multirow{7}{*}{\color{gray}Zero-shot} & \color{gray}Qwen3-VL (base) & \color{gray}32.0 & \color{gray}14.3 & \color{gray}17.7 & \color{gray}16.4 & \color{gray}20.6 & \color{gray}8.9 & \color{gray}72.4 & \color{gray}49.7 & \color{gray}45.5 & \color{gray}69.1 & \color{gray}65.9 & \color{gray}14.8 & \color{gray}4.7 & \color{gray}7.0 & \color{gray}52.6 & \color{gray}53.7 & \color{gray}14.3 & \color{gray}71.5 & \color{gray}63.0 & \color{gray}75.5 & \color{gray}61.8 & \color{gray}83.9 & \color{gray}1.3 & \color{gray}24.5 & \color{gray}57.5 & \color{gray}13.1 & \color{gray}0.8 & \color{gray}35.9 \\
 & \color{gray}GPT-6 Astra & \color{gray}53.7 & \color{gray}15.0 & \color{gray}14.8 & \color{gray}17.8 & \color{gray}21.1 & \color{gray}4.4 & \color{gray}80.8 & \color{gray}79.7 & \color{gray}45.1 & \color{gray}81.3 & \color{gray}67.7 & \color{gray}52.8 & \color{gray}47.9 & \color{gray}18.1 & \color{gray}69.6 & \color{gray}30.6 & \color{gray}9.2 & \color{gray}83.3 & \color{gray}80.8 & \color{gray}68.8 & \color{gray}78.2 & \color{gray}97.2 & \color{gray}95.1 & \color{gray}25.6 & \color{gray}59.4 & \color{gray}38.3 & \color{gray}0.2 & \color{gray}48.9 \\
 & \color{gray}GPT-6.1 Sol & \color{gray}50.1 & \color{gray}15.9 & \color{gray}15.3 & \color{gray}17.9 & \color{gray}20.7 & \color{gray}4.1 & \color{gray}80.9 & \color{gray}76.9 & \color{gray}42.8 & \color{gray}79.9 & \color{gray}68.1 & \color{gray}48.4 & \color{gray}47.3 & \color{gray}17.9 & \color{gray}68.1 & \color{gray}28.2 & \color{gray}9.9 & \color{gray}82.1 & \color{gray}80.0 & \color{gray}69.1 & \color{gray}77.6 & \color{gray}97.0 & \color{gray}94.9 & \color{gray}25.5 & \color{gray}58.3 & \color{gray}37.1 & \color{gray}0.2 & \color{gray}45.8 \\
 & \color{gray}GPT-6 Luna & \color{gray}32.4 & \color{gray}20.1 & \color{gray}17.7 & \color{gray}15.8 & \color{gray}17.2 & \color{gray}4.3 & \color{gray}74.8 & \color{gray}51.7 & \color{gray}41.6 & \color{gray}76.7 & \color{gray}66.7 & \color{gray}33.9 & \color{gray}33.1 & \color{gray}16.3 & \color{gray}72.5 & \color{gray}43.1 & \color{gray}6.7 & \color{gray}61.9 & \color{gray}60.3 & \color{gray}65.8 & \color{gray}58.9 & \color{gray}80.2 & \color{gray}37.1 & \color{gray}17.0 & \color{gray}60.6 & \color{gray}27.3 & \color{gray}0.2 & \color{gray}40.6 \\
 & \color{gray}Claude Opus 5.5 & \color{gray}58.5 & \color{gray}19.7 & \color{gray}20.7 & \color{gray}21.2 & \color{gray}23.4 & \color{gray}13.6 & \color{gray}81.8 & \color{gray}63.4 & \color{gray}49.4 & \color{gray}92.1 & \color{gray}68.7 & \color{gray}57.9 & \color{gray}43.8 & \color{gray}19.2 & \color{gray}78.4 & \color{gray}63.9 & \color{gray}4.4 & \color{gray}89.0 & \color{gray}82.5 & \color{gray}74.9 & \color{gray}74.8 & \color{gray}97.3 & \color{gray}91.2 & \color{gray}33.0 & \color{gray}70.5 & \color{gray}41.7 & \color{gray}0.4 & \color{gray}53.5 \\
 & \color{gray}Claude Sonnet 5.5 & \color{gray}54.2 & \color{gray}16.3 & \color{gray}16.7 & \color{gray}20.3 & \color{gray}22.9 & \color{gray}10.0 & \color{gray}78.9 & \color{gray}52.5 & \color{gray}48.2 & \color{gray}87.7 & \color{gray}68.4 & \color{gray}43.8 & \color{gray}35.9 & \color{gray}11.6 & \color{gray}80.7 & \color{gray}28.7 & \color{gray}5.1 & \color{gray}83.3 & \color{gray}78.8 & \color{gray}72.5 & \color{gray}71.4 & \color{gray}97.4 & \color{gray}68.8 & \color{gray}25.6 & \color{gray}66.7 & \color{gray}37.2 & \color{gray}0.3 & \color{gray}49.4 \\
 & \color{gray}Gemini 3.1 Pro & \color{gray}49.9 & \color{gray}15.8 & \color{gray}15.5 & \color{gray}21.8 & \color{gray}24.7 & \color{gray}3.6 & \color{gray}67.9 & \color{gray}49.9 & \color{gray}25.0 & \color{gray}80.7 & \color{gray}61.0 & \color{gray}44.3 & \color{gray}27.9 & \color{gray}14.6 & \color{gray}70.5 & \color{gray}50.9 & \color{gray}6.0 & \color{gray}85.5 & \color{gray}78.8 & \color{gray}70.2 & \color{gray}66.3 & \color{gray}32.0 & \color{gray}18.6 & \color{gray}38.7 & \color{gray}60.4 & \color{gray}19.4 & \color{gray}1.2 & \color{gray}46.0 \\
\midrule
\multirow{5}{*}{EarthDial} & DINOv3-Web & \cellcolor{indom}74.1 & \cellcolor{indom}33.1 & \cellcolor{indom}31.2 & \cellcolor{indom}49.0 & \cellcolor{indom}40.4 & \cellcolor{indom}14.7 & \cellcolor{indom}66.4 & \cellcolor{indom}91.6 & \cellcolor{indom}\textbf{89.4} & \cellcolor{indom}98.2 & \cellcolor{indom}87.8 & \cellcolor{indom}79.6 & \cellcolor{indom}70.8 & \cellcolor{indom}66.2 & \cellcolor{indom}84.2 & \cellcolor{indom}88.0 & \cellcolor{indom}\textbf{99.1} & \textbf{99.2} & \textbf{81.5} & \textbf{76.2} & 82.4 & 82.0 & \textbf{0.0} & \textbf{202.9} & 61.6 & 1.8 & 0.6 & \textbf{14.5} \\
 & DINOv3-Sat & \cellcolor{indom}73.1 & \cellcolor{indom}\textbf{35.1} & \cellcolor{indom}31.1 & \cellcolor{indom}48.6 & \cellcolor{indom}\textbf{51.4} & \cellcolor{indom}7.9 & \cellcolor{indom}59.9 & \cellcolor{indom}\textbf{93.0} & \cellcolor{indom}87.9 & \cellcolor{indom}\textbf{98.3} & \cellcolor{indom}87.9 & \cellcolor{indom}79.7 & \cellcolor{indom}70.7 & \cellcolor{indom}67.9 & \cellcolor{indom}82.8 & \cellcolor{indom}86.6 & \cellcolor{indom}96.8 & 99.0 & 78.7 & 74.8 & 83.0 & 68.2 & \textbf{0.0} & 201.9 & 61.4 & 2.0 & 0.7 & 11.3 \\
 & TerraMind & \cellcolor{indom}64.8 & \cellcolor{indom}32.8 & \cellcolor{indom}31.0 & \cellcolor{indom}46.8 & \cellcolor{indom}35.5 & \cellcolor{indom}2.8 & \cellcolor{indom}\textbf{69.3} & \cellcolor{indom}91.4 & \cellcolor{indom}88.2 & \cellcolor{indom}\textbf{98.3} & \cellcolor{indom}\textbf{88.3} & \cellcolor{indom}\textbf{80.6} & \cellcolor{indom}71.3 & \cellcolor{indom}58.8 & \cellcolor{indom}86.3 & \cellcolor{indom}88.0 & \cellcolor{indom}94.8 & 99.1 & 63.6 & 75.6 & 76.2 & 60.6 & \textbf{0.0} & 172.5 & 62.0 & 2.0 & \textbf{0.8} & 8.7 \\
 & Early fusion & \cellcolor{indom}58.6 & \cellcolor{indom}32.6 & \cellcolor{indom}30.6 & \cellcolor{indom}46.3 & \cellcolor{indom}25.4 & \cellcolor{indom}9.7 & \cellcolor{indom}63.5 & \cellcolor{indom}92.4 & \cellcolor{indom}84.0 & \cellcolor{indom}98.2 & \cellcolor{indom}88.0 & \cellcolor{indom}77.5 & \cellcolor{indom}69.3 & \cellcolor{indom}50.0 & \cellcolor{indom}85.7 & \cellcolor{indom}\textbf{88.9} & \cellcolor{indom}92.4 & 96.8 & 73.8 & 75.7 & 74.5 & 66.4 & \textbf{0.0} & 167.9 & 65.2 & 3.2 & 0.4 & 13.9 \\
 & RGB reproj. & \cellcolor{indom}\textbf{77.2} & \cellcolor{indom}35.0 & \cellcolor{indom}\textbf{31.3} & \cellcolor{indom}\textbf{49.2} & \cellcolor{indom}40.5 & \cellcolor{indom}\textbf{15.8} & \cellcolor{indom}63.5 & \cellcolor{indom}\textbf{93.0} & \cellcolor{indom}87.7 & \cellcolor{indom}98.0 & \cellcolor{indom}87.4 & \cellcolor{indom}80.3 & \cellcolor{indom}\textbf{76.2} & \cellcolor{indom}\textbf{68.5} & \cellcolor{indom}\textbf{97.7} & \cellcolor{indom}86.1 & \cellcolor{indom}98.7 & 98.8 & 80.0 & 75.7 & \textbf{84.7} & \textbf{87.3} & \textbf{0.0} & 200.8 & \textbf{65.8} & \textbf{4.5} & 0.4 & 9.1 \\
\midrule
\multirow{4}{*}{EarthGPT} & DINOv3-Web & 13.1 & 0.0 & 0.1 & 24.0 & 53.9 & \textbf{0.0} & 8.3 & 47.5 & 43.3 & 25.9 & 0.3 & 4.4 & 8.8 & 6.7 & 46.5 & 5.1 & \textbf{3.0} & \cellcolor{indom}90.1 & \cellcolor{indom}76.4 & \cellcolor{indom}77.8 & \cellcolor{indom}84.1 & \cellcolor{indom}92.5 & \cellcolor{indom}81.3 & \cellcolor{indom}184.0 & \textbf{53.8} & 1.2 & \textbf{0.0} & 23.2 \\
 & DINOv3-Sat & 7.5 & 0.7 & 0.0 & 32.4 & 47.0 & \textbf{0.0} & 1.9 & 47.2 & 17.4 & 27.8 & 0.2 & 4.3 & 2.3 & 7.4 & 42.4 & 24.1 & 0.7 & \cellcolor{indom}90.3 & \cellcolor{indom}66.8 & \cellcolor{indom}74.8 & \cellcolor{indom}78.2 & \cellcolor{indom}74.0 & \cellcolor{indom}54.2 & \cellcolor{indom}165.7 & 48.7 & 1.1 & \textbf{0.0} & 29.1 \\
 & TerraMind & 5.3 & \textbf{6.2} & \textbf{2.2} & \textbf{42.3} & 35.1 & \textbf{0.0} & 4.0 & \textbf{54.6} & 51.8 & 26.3 & 0.1 & 7.3 & \textbf{12.4} & 6.9 & \textbf{51.5} & \textbf{47.7} & 0.3 & \cellcolor{indom}85.5 & \cellcolor{indom}57.4 & \cellcolor{indom}74.5 & \cellcolor{indom}79.9 & \cellcolor{indom}65.8 & \cellcolor{indom}35.9 & \cellcolor{indom}163.6 & 51.9 & 1.3 & \textbf{0.0} & 28.1 \\
 & RGB reproj. & \textbf{26.1} & 2.2 & 1.0 & 26.3 & \textbf{55.5} & \textbf{0.0} & \textbf{24.3} & 45.6 & \textbf{58.8} & \textbf{36.4} & \textbf{11.9} & \textbf{15.7} & 11.8 & \textbf{15.4} & 48.5 & 45.8 & 1.1 & \cellcolor{indom}\textbf{92.7} & \cellcolor{indom}\textbf{76.9} & \cellcolor{indom}\textbf{79.7} & \cellcolor{indom}\textbf{87.0} & \cellcolor{indom}\textbf{96.6} & \cellcolor{indom}\textbf{93.4} & \cellcolor{indom}\textbf{195.5} & 52.6 & \textbf{4.2} & \textbf{0.0} & \textbf{31.4} \\
\midrule
\multirow{5}{*}{BEN.txt} & DINOv3-Web & 1.6 & \textbf{6.2} & \textbf{8.0} & 5.8 & 6.1 & \textbf{0.0} & \textbf{0.1} & 45.4 & 0.0 & \textbf{2.1} & 0.2 & 34.7 & \textbf{13.1} & \textbf{15.3} & 51.5 & 27.3 & 0.0 & 9.2 & 11.2 & 56.9 & 1.4 & 0.0 & \textbf{0.0} & \textbf{0.0} & \cellcolor{indom}78.2 & \cellcolor{indom}62.4 & \cellcolor{indom}44.8 & \cellcolor{indom}82.0 \\
 & DINOv3-Sat & 1.8 & \textbf{6.2} & \textbf{8.0} & 5.8 & 6.0 & \textbf{0.0} & 0.0 & \textbf{50.9} & 0.0 & 0.0 & 0.0 & 35.6 & 8.2 & 12.9 & 48.5 & 26.9 & 0.0 & 6.5 & 11.2 & 56.0 & 0.0 & 0.0 & \textbf{0.0} & \textbf{0.0} & \cellcolor{indom}78.9 & \cellcolor{indom}62.3 & \cellcolor{indom}45.1 & \cellcolor{indom}82.0 \\
 & TerraMind & 0.9 & \textbf{6.2} & \textbf{8.0} & \textbf{5.9} & \textbf{6.3} & \textbf{0.0} & 0.0 & 45.6 & 0.3 & 0.0 & 0.0 & 40.4 & 11.3 & 8.0 & 51.5 & 26.9 & 0.1 & 3.5 & 7.0 & 60.1 & 1.1 & 0.0 & \textbf{0.0} & \textbf{0.0} & \cellcolor{indom}\textbf{81.1} & \cellcolor{indom}\textbf{63.7} & \cellcolor{indom}\textbf{46.7} & \cellcolor{indom}\textbf{84.2} \\
 & Early fusion & 0.8 & \textbf{6.2} & \textbf{8.0} & 5.8 & 6.0 & \textbf{0.0} & 0.0 & 45.6 & 5.1 & 0.0 & 0.0 & \textbf{45.7} & 11.7 & 11.7 & 54.4 & 15.3 & 0.0 & 4.5 & 7.9 & \textbf{60.2} & 12.8 & 0.0 & \textbf{0.0} & \textbf{0.0} & \cellcolor{indom}78.5 & \cellcolor{indom}63.3 & \cellcolor{indom}45.9 & \cellcolor{indom}82.8 \\
 & RGB reproj. & \textbf{2.0} & \textbf{6.2} & \textbf{8.0} & 5.8 & 6.0 & \textbf{0.0} & \textbf{0.1} & 45.6 & \textbf{20.8} & 1.8 & \textbf{1.1} & 37.5 & 0.6 & 12.0 & \textbf{55.3} & \textbf{39.8} & \textbf{4.1} & \textbf{10.7} & \textbf{18.2} & 57.2 & \textbf{24.6} & \textbf{2.4} & \textbf{0.0} & \textbf{0.0} & \cellcolor{indom}78.8 & \cellcolor{indom}\textbf{63.7} & \cellcolor{indom}45.8 & \cellcolor{indom}82.8 \\
\bottomrule
\end{tabular}}\end{sidewaystable*}

\subsection{Frozen Versus Trained Neck}
\label{appendix:neck}

\Cref{tab:neck_all} trains re-projection in both parameter regimes of \cref{appendix:large_scale_setup}. With a \emph{trained neck}, Qwen's mergers are updated as full-rank weights, giving the same trainable budget as the swapped encoders (241.2M), whose fresh mergers must be learned from scratch. With a \emph{frozen neck}, the pre-aligned mergers stay fixed and LoRA adapts the vision encoder instead (157.3M), as in \cref{tab:main}.

\paragraph{Freezing the neck is better and cheaper.} With 83.9M fewer trainable parameters, the frozen neck improves 20 of 28 tracks and four of the six group means: EarthGPT ($+2.2$), EarthDial MS ($+1.3$), BigEarthNet.txt ($+1.2$) and EarthDial SAR ($+0.3$). It is behind on EarthDial RGB ($-0.5$) and TIR ($-4.2$), where the trained neck helps most on free-text and grounding tracks. Training the neck moves the pretrained mergers far from their initialization within one epoch (relative change $\lVert W-W_0\rVert/\lVert W_0\rVert$ of 0.30 on BigEarthNet.txt), and the frozen-neck runs end with a lower training loss. This is consistent with the trained neck partly overwriting the alignment that the frozen neck preserves.

\paragraph{Re-projection does not depend on it.} At the same trainable budget as the learned encoders, re-projection still has the best EarthDial TIR (43.9 vs.\ 40.6), EarthDial MS (83.3 vs.\ 81.3) and EarthGPT (85.5 vs.\ 83.7) means. It trails on BigEarthNet.txt (66.6 vs.\ 68.9 for TerraMind), EarthDial RGB (47.1 vs.\ 47.9 for DINOv3-Sat) and SAR (91.2 vs.\ 91.8), by at most 2.3 points. The matched-regime picture is therefore parity, not a deficit that the frozen neck hides.

\paragraph{What re-projection gains comes from what it keeps.} Only variants that keep Qwen's vision encoder can reuse its pre-aligned neck; swapped encoders have no such neck for their features and must learn one. The frozen-neck gain in \cref{tab:main} is thus available to re-projection by construction, and it comes with fewer trainable parameters, not more. This fits our hypothesis: the advantage comes from the pretrained alignment that re-projection leaves intact, not from extra capacity.

\begin{table}[b]\centering\footnotesize\setlength{\tabcolsep}{2.2pt}
\caption{\textbf{Keeping Qwen's neck frozen is better and cheaper, but re-projection does not depend on it.} Re-projection with Qwen's mergers kept frozen and LoRA on the vision encoder (\emph{frozen}, as in \cref{tab:main}) or trained as full-rank weights (\emph{trained}), the same budget as the swapped encoders, which must always learn new mergers. \emph{Params}: trainable parameters. Cells as in \cref{tab:main}. $\Delta$: frozen minus trained. Freezing the neck helps on 20 of 28 tracks and four of six group means with 83.9M fewer parameters; with a trained neck, re-projection still has the best EarthDial TIR, EarthDial MS and EarthGPT means and trails elsewhere by at most 2.3 points. \textbf{Bold}: best among trained-neck rows.}
\label{tab:neck_all}\vspace{3pt}
\begin{tabular*}{\columnwidth}{@{\extracolsep{\fill}}lr cccc cc@{}}\toprule
 & & \multicolumn{4}{c}{EarthDial} & & \\\cmidrule(lr){3-6}
 & Params & RGB & TIR & SAR & MS & EGPT & BEN \\\midrule
Re-projection (frozen) & 157.3M & 46.6 & 39.7 & 91.5 & 84.6 & 87.7 & 67.8 \\
Re-projection (trained) & 241.2M & 47.1 & \textbf{43.9} & 91.2 & \textbf{83.3} & \textbf{85.5} & 66.6 \\
\quad\emph{$\Delta$} & \emph{\textminus83.9M} & \emph{\textminus0.5} & \emph{\textminus4.2} & \emph{+0.3} & \emph{+1.3} & \emph{+2.2} & \emph{+1.2} \\\midrule
DINOv3-Web & 241.2M & 45.6 & 40.6 & \textbf{91.8} & 81.3 & 83.7 & 66.9 \\
DINOv3-Sat & 241.2M & \textbf{47.9} & 33.9 & \textbf{91.8} & 80.8 & 73.1 & 67.1 \\
TerraMind & 241.2M & 42.2 & 36.1 & 91.6 & 80.0 & 66.5 & \textbf{68.9} \\
\bottomrule\end{tabular*}\end{table}

\subsection{RGB vs.\ Rendered Views}
\label{appendix:rgb_vs_views}

To separate the contribution of the rendered views from that of the recipe, we train Qwen3-VL a second time with RGB only: the same records, frozen neck and vision LoRA, but only the true-color image (or the single rendering of a SAR or thermal source). The two inputs differ only on the multispectral tracks, the six of the EarthDial MS suite and the four of BigEarthNet.txt (\cref{tab:rgb_vs_views}), and, in the few-shot experiments, on STARCOP and EuroSAT (\cref{tab:extra_channels}). On all other EarthDial tracks both runs receive identical inputs, so their differences there (up to 12.5 ROUGE-L on UCM and 7.3 on HIT-UAV region descriptions) measure run-to-run variation rather than an effect of the views (\cref{appendix:large_scale_evaluation}).

\paragraph{Large scale.} The only large gain is the MAG1C view on STARCOP ($+17.6$). On every other multispectral track, the views change results by at most 2.2 points in either direction: from $-1.9$ (UHI temperature) to $+2.2$ (LCZ) on EarthDial MS, with no change on BigEarthNet-S2 (80.3 for both), and within 0.4 points on every BigEarthNet.txt track, whose means coincide (67.8). Without STARCOP, the EarthDial MS means of the two runs differ by 0.3 points (81.7 vs.\ 82.0), well within the run-to-run variation above.

\paragraph{Few-shot.} The same pattern holds when labels are scarce. On STARCOP, MAG1C raises balanced accuracy by 22--30 points at every budget from 32 to 256 samples (significant at each, two-sided Welch $t$-test) and by 19.8 points with full data ($p{=}0.06$, as RGB-only repeats vary widely); with MAG1C, 32 samples already exceed RGB-only training on all 3{,}169 samples (83.8 vs.\ 79.3). On EuroSAT, the spectral-index views change balanced accuracy by $-2.3$ to $+4.8$ points, never significantly, and RGB alone reaches 97.0 with full data. Gemma~4 shows the same behavior (\cref{appendix:gemma_few}).

\paragraph{Reading.} MAG1C is an expert-designed product that encodes methane absorption, which no RGB composite shows; the spectral indices also use NIR and SWIR bands absent from RGB, but on these land-cover benchmarks the RGB image most probably already carries what the task needs. This agrees with the ablation of \citet{kim2026unlocking}, where the same views help zero-shot Gemini~2.5 with a plain prompt but add little once it reasons step by step. Since the views multiply the input length (about 1{,}700 instead of 360 tokens per EarthDial record), they are best used selectively, for informative products such as MAG1C.

\begin{table}[t]\centering\small\setlength{\tabcolsep}{4pt}
\caption{\textbf{Rendered views help only where RGB lacks the information.} In-domain results of Qwen3-VL with the frozen pretrained neck and vision LoRA, trained once with RGB only and once with re-projection (RGB plus all rendered views), on every track where the two inputs differ. Primary metric per track as in \cref{tab:transfer_full} (ED MS: EarthDial multispectral suite). The MAG1C view on STARCOP is the only large gain; on all other tracks, the views change results by at most 2.2 points in either direction.}
\label{tab:rgb_vs_views}\vspace{3pt}
\begin{tabular*}{\columnwidth}{@{\extracolsep{\fill}}ll ccc}\toprule
Corpus & Track & RGB only & Re-proj. & $\Delta$ \\\midrule
\multirow{6}{*}{ED MS} & BEN-S2 & 80.3 & 80.3 & \phantom{+}0.0 \\
 & LCZ & 74.0 & 76.2 & +2.2 \\
 & TreeSat & 67.8 & 68.5 & +0.7 \\
 & STARCOP & 80.1 & 97.7 & +17.6 \\
 & UHI temp. & 88.0 & 86.1 & $-$1.9 \\
 & UHI factors & 98.2 & 98.7 & +0.5 \\
\midrule
\multirow{4}{*}{BEN} & Binary & 79.2 & 78.8 & $-$0.4 \\
 & BBox & 63.5 & 63.7 & +0.2 \\
 & Caption & 45.6 & 45.8 & +0.2 \\
 & MCQ & 82.8 & 82.8 & \phantom{+}0.0 \\
\bottomrule\end{tabular*}\end{table}

\subsection{Few-shot Training Setup}
\label{appendix:fewshot_setup}

\paragraph{One shared protocol.}
We adapt four model configurations to six downstream classification tasks: QuakeSet, Kuro Siwo, ForestNet, LandCoverNet (LCN), STARCOP and ten-class EuroSAT. Each configuration is trained on 32, 64, 128 and 256 labeled tiles and on the full training pool, with five repeats per budget (150 trainings per configuration). Within a task, all configurations share the same training tiles, rendered views, prompts, answers, validation and test pools, LoRA rank, learning rate, effective batch size and stopping rule.
\begin{itemize}
    \item \emph{Qwen (cold start)}: Qwen3-VL-4B-Instruct with a new rank-64 LoRA on its language model and vision encoder and frozen mergers, as in the frozen-neck regime of \cref{appendix:large_scale_setup}.
    \item \emph{Qwen (warm start)}: the same model and LoRA, initialized from one of the corpus-trained re-projection adapters of \cref{appendix:large_scale_setup}. For each task, we evaluate the EarthDial, EarthGPT and BigEarthNet.txt adapters zero-shot on the task's validation split and keep the one with the highest balanced accuracy, breaking ties by accuracy (\cref{appendix:warm_start_zero_shot}).
    \item \emph{Gemma~4}: Gemma-4-E4B-it with a new rank-64 LoRA on all linear layers of its language model and vision encoder (\cref{appendix:gemma_few}).
    \item \emph{TerraMind--Qwen}: a frozen TerraMind-1.0-large encoder replaces Qwen's vision encoder and is connected through freshly initialized mergers, as for the swapped encoders of \cref{appendix:large_scale_setup} (\cref{appendix:tm_baselines}).
\end{itemize}
Unless stated otherwise, architectures and inputs follow \cref{appendix:large_scale_setup}; only the optimization settings below differ. Qwen (cold start) and Gemma~4 additionally train paired RGB-only arms on the same tiles: STARCOP without the MAG1C map, and EuroSAT without the five spectral renderings (\cref{appendix:rgb_vs_views}). This gives 700 training runs in total.

\paragraph{Optimization.}
All configurations share these settings: (i) a learning rate of $2\times10^{-4}$, weight decay of $10^{-3}$, and an effective batch size of 16 tiles; (ii) BF16 weights without quantization, with gradient checkpointing enabled; (iii) a 2{,}048-token context length; and (iv) loss computed on the assistant's response only. Qwen and TerraMind--Qwen use AdamW with 8-bit optimizer states, linear decay after 10 warmup updates, gradient clipping at 1.0, and micro-batches of 4 with 4 gradient accumulation steps. For the learning rate schedule, warmup, and gradient clipping, Gemma~4 follows the official Unsloth recipe (cosine decay, 3\% warmup, and clipping at 0.3), using full-precision AdamW states and micro-batches of 1 with 16 accumulation steps. Qwen and Gemma~4 are trained with Unsloth, whereas TerraMind--Qwen is trained with Hugging Face Transformers and PEFT. Each run executes on a single A100-80GB GPU.

\begin{table}[t]\centering\footnotesize\renewcommand{\arraystretch}{1.1}
\caption{\textbf{With few labels, MAG1C helps at every budget; spectral indices do not.} Balanced accuracy (\%, mean$\pm$SD over 5 repeats; same training selections in both arms) of Qwen3-VL + LoRA with RGB only vs.\ RGB plus rendered views. \emph{STARCOP} (methane plumes, 2 classes): the MAG1C view raises balanced accuracy by 22--30 points at every budget up to 256 samples (all significant) and by 19.8 with full data ($p{=}0.06$, as RGB-only repeats vary widely); with MAG1C, 32 samples exceed RGB-only training on all 3{,}169 samples. \emph{EuroSAT} (land cover, 10 classes): the spectral-index views bring no consistent gain, and RGB alone reaches 97.0 with full data. $\Delta$: views minus RGB only, from unrounded means; green with $^\dagger$: significant ($p<0.05$, two-sided Welch $t$-test).}
\label{tab:extra_channels}\vspace{3pt}
\begin{tabular*}{\columnwidth}{@{\extracolsep{\fill}}l ccc@{}}\toprule
$k$ & RGB only & RGB + views & $\Delta$ \\\midrule
\multicolumn{4}{@{}l}{\makebox[0pt][l]{\textbf{STARCOP} \,{\color{gray}view: MAG1C}}}\\[1pt]
32 & 53.7\std{4.9} & 83.8\std{8.2} & $+$30.1$^\dagger$ \\
64 & 69.2\std{2.6} & 91.4\std{3.5} & $+$22.2$^\dagger$ \\
128 & 71.8\!\std{\!12.6} & 95.2\std{1.2} & $+$23.4$^\dagger$ \\
256 & 73.4\!\std{\!16.6} & 98.1\std{0.5} & $+$24.7$^\dagger$ \\
Full & 79.3\!\std{\!16.6} & 99.1\std{0.4} & $+$19.8 \\\midrule
\multicolumn{4}{@{}l}{\makebox[0pt][l]{\textbf{EuroSAT} \,{\color{gray}views: five spectral renderings}}}\\[1pt]
32 & 70.3\!\std{\!10.8} & 75.1\std{5.5} & $+$4.8 \\
64 & 79.6\std{9.1} & 77.9\std{7.5} & $-$1.7 \\
128 & 86.3\std{2.8} & 85.4\std{6.6} & $-$0.9 \\
256 & 90.0\std{4.6} & 87.6\std{6.1} & $-$2.3 \\
Full & 97.0\std{1.4} & 97.7\std{0.4} & $+$0.7 \\\bottomrule
\end{tabular*}\end{table}
\paragraph{Early stopping.}
Each run tracks the loss on a fixed validation set of 256 tiles (170 for Kuro Siwo, 47 for LCN). Few-shot runs validate every 10 updates, up to a ceiling of 400 updates. Full-data runs have a 20-epoch ceiling and validate about once per epoch. Ceilings and intervals, in updates: QuakeSet 2{,}840/142, Kuro Siwo 5{,}000/250, ForestNet 1{,}520/76, LCN 1{,}940/97, STARCOP 3{,}980/199 and EuroSAT 23{,}600/1{,}180.
Training stops after five consecutive validations without improving the best loss by more than $10^{-3}$, and the checkpoint with the lowest validation loss is restored and evaluated on the test set; no other checkpoint is evaluated. No few-shot run reached the full ceiling. The median selected checkpoint is at update 20 (40 for TerraMind--Qwen), and the median run stops at update 70 (90). Full-data runs select a checkpoint after 1 to 16 epochs. The ceiling is therefore an upper bound rather than a fixed budget, and runs receive different numbers of updates.

\paragraph{Training tiles.}
\label{appendix:few_shot_tiles}
The budget $k$ counts labeled examples (tiles), not individual images: a tile contributes several images when it has temporal pairs or rendered views. For each repeat $s\in\{0,\dots,4\}$, the tiles are drawn once and nested ($32\subset64\subset128\subset256$), and every configuration trains on exactly the same tile IDs. Class proportions follow the saved draws, so not every set is balanced; the 128-tile QuakeSet set, for instance, has 53 negatives and 75 positives. Few-shot sets come from a narrower pool than the full training set:
\begin{itemize}
    \item QuakeSet excludes negatives whose two acquisitions are identical. This is in order to avoid model shortcutting the task by just classifying as non-disastrous only identical images: a simple pixel-difference threshold reaches 88.6\% balanced accuracy on the unfiltered split. This explains the discrepancy in metrics between the QuakeSet metrics on \cref{appendix:large_scale_evaluation} (which keep the original set) and the curated one.
    \item Kuro Siwo keeps only flooded chips and hard negatives.
    \item ForestNet and LCN draw from training sites of the test region; at 256 tiles their per-site caps were raised so that the draw remains feasible. There is still no overlap between the sets.
\end{itemize}
Full-data runs use every eligible training tile from all regions: 2{,}266, 4{,}000, 1{,}206, 1{,}546, 3{,}169 and 18{,}880 tiles, in the order of the task list. Going from 256 tiles to the full pool therefore changes the composition of the training set as well as its size.

\subsection{Few-shot Evaluation Protocol}
\label{appendix:fewshot_evaluation}
\begin{table*}[t]\centering\small\setlength{\tabcolsep}{4pt}
\caption{\textbf{A swapped sensor encoder needs many more labels.} TerraMind-L encoder connected to Qwen3-VL through freshly initialized mergers, trained with LoRA on $k$ labeled samples per task (balanced accuracy, \%, mean$\pm$SD over 5 repeats). \emph{\% data}: $k$ over the full training-set size, averaged over tasks; \emph{\% perf.}: score$_k$/score$_\text{full}$, averaged over tasks (for the encoder baseline, relative to this model's full-data score). With full data, the model is within 4.5 points of re-projection on average (\cref{tab:fewshot}), closest on QuakeSet and furthest behind on ForestNet. With few labels it falls behind: it reaches 81\% of its full-data performance at $k{=}256$, against 98\% for re-projection, with much larger variation across repeats. The $k{=}0$ row uses untrained mergers and is near chance.}
\label{tab:fewshot_terramind}\vspace{3pt}
\begin{tabular*}{\textwidth}{@{\extracolsep{\fill}}l cc cc cc rr}\toprule
 & \multicolumn{2}{c}{SAR} & \multicolumn{2}{c}{RGB} & \multicolumn{2}{c}{MS} & {\itshape \% data} & {\itshape \%perf.} \\ \cmidrule(lr){2-3}\cmidrule(lr){4-5}\cmidrule(lr){6-7}\cmidrule(lr){8-9} 
Samples $k$ & QuakeSet & Kuro Siwo & ForestNet & LCN & STARCOP & EuroSAT & \multicolumn{2}{c}{\itshape (avg.)} \\\midrule
\color{gray}0-shot (Fresh Init) & \color{gray}50.1\std{0.0} & \color{gray}49.9\std{0.0} & \color{gray}33.3\std{0.0} & \color{gray}35.1\std{0.0} & \color{gray}56.6\std{0.0} & \color{gray}12.8\std{0.0} & {\itshape \color{gray}0.0} & {\itshape \color{gray}51} \\
32-shot & 57.3\!\std{\!16.6} & 60.1\std{7.1} & 42.3\!\std{\!12.5} & 58.5\std{5.9} & 74.1\std{7.4} & 46.0\std{7.0} & {\itshape 1.4} & {\itshape 71} \\
64-shot & 63.3\!\std{\!17.7} & 56.6\std{8.8} & 44.6\std{8.1} & 62.3\std{7.4} & 78.0\std{8.0} & 50.7\std{4.6} & {\itshape 2.7} & {\itshape 74} \\
128-shot & 55.8\std{8.8} & 52.6\std{5.5} & 49.4\!\std{\!10.9} & 67.3\std{4.7} & 83.5\std{5.6} & 59.2\!\std{\!10.9} & {\itshape 5.4} & {\itshape 76} \\
256-shot & 69.7\!\std{\!11.6} & 50.8\std{1.2} & 51.1\!\std{\!16.0} & 65.4\std{9.1} & 79.1\std{3.9} & 73.2\std{2.2} & {\itshape 10.8} & {\itshape 81} \\
\midrule
Full Data & 81.0\std{9.7} & 71.4\std{0.9} & 59.1\!\std{\!10.3} & 81.1\std{5.5} & 95.9\std{1.6} & 95.7\std{0.7} & {\itshape 100.0} & {\itshape 100} \\
Best Encoder Baseline & 80.5\std{8.5} & 76.4\std{1.0} & 72.1\std{2.0} & 90.5\std{0.3} & 83.0\std{0.8} & 91.1\std{0.5} & {\itshape 100.0} & {\itshape 104} \\

\midrule\textit{Full train size} & 2266 & 4000 & 1206 & 1546 & 3169 & 18880 & & \\
\bottomrule\end{tabular*}\end{table*}
\paragraph{Test pools.}
Each task has one frozen test pool:
\begin{itemize}
    \item QuakeSet: 110 pairs from the four test events that contain real negatives (57 damaged, 53 undamaged). No pair has identical acquisitions.
    \item Kuro Siwo: 1{,}182 chips (843 floods, 339 hard negatives with permanent water).
    \item ForestNet and LCN: 289 and 893 tiles from the held-out region.
    \item STARCOP: 342 tiles (166 with a plume).
    \item EuroSAT: 2{,}713 tiles.
\end{itemize}
Sample IDs are disjoint between training, validation and test. This does not guarantee geographic independence: ForestNet validation and test share 21 grid cells, and EuroSAT IDs carry no location. Every model, trained or zero-shot, is scored on the same IDs, so all comparisons are paired.

\paragraph{Inputs and prompts.}
Evaluation reuses the training renderers and prompt builder, so each model sees at test time the views and preprocessing it was trained with. The prompt lists the views in order with a one-line description of each, then asks the question with its answer format, e.g.\ ``Was this area affected by an earthquake? Answer in one word (Yes or No).'' RGB-only arms drop the descriptions of the missing views and keep the rest of the prompt. Zero-shot rows use the same prompts.

\paragraph{Decoding.}
All models decode greedily with a limit of 64 new tokens. Qwen is served with vLLM, with LoRA enabled on the vision encoder. A Qwen evaluation refuses to finish if any answer reaches the token limit; none did. Gemma~4 (with its non-thinking chat template) and TerraMind--Qwen generate with Transformers in batches of 4. Prompts and parsers are shared, but tokenizers, chat templates and numerical kernels differ between backends.

\paragraph{Answer parsing.}
\begin{itemize}
    \item Yes/no reads the leading word; otherwise exactly one of ``yes'' and ``no'' must occur.
    \item ForestNet and LCN accept a reply that is a single option word, or that contains exactly one distinct option as a whole word.
    \item EuroSAT accepts only one of the ten class names, spelled exactly, after stripping whitespace.
\end{itemize}
Unparsable answers count as wrong. After training they are rare: 0.005--0.15\% of test answers, depending on the configuration.

\paragraph{Metrics and uncertainty.}
The primary metric is balanced accuracy, the mean recall over the classes present in the test pool; chance is 50\% for the binary tasks, 33.3\% for ForestNet and LCN, and 10\% for EuroSAT. Each trained cell is the mean $\pm$ sample standard deviation over five repeats (``seeds'' in the table captions). In few-shot runs, the repeat index selects the training tiles and the training seed is fixed; full-data repeats share their training set and vary the training seed. The standard deviation therefore reflects the choice of training tiles and the training order, not test-set sampling, and the repeats overlap rather than forming independent datasets. Zero-shot rows are evaluated once and have no spread. Event-clustered bootstrap intervals (1{,}000 resamples) for every run are released with the results. Differences between two configurations (RGB only vs.\ rendered views, warm vs.\ cold start, merging) are tested with a two-sided Welch $t$-test over the five repeats.

\paragraph{Labels beyond the budget.}
The budget $k$ does not include the validation labels. These drive early stopping in every configuration, including the TerraMind specialists (\cref{appendix:tm_fss}), and also select the initial adapter for the Qwen warm starts. Test labels are used only for the final scores.

\subsection{Few-shot Adaptation with a Sensor Specific Encoder}
\label{appendix:tm_baselines}

\newlength{\mswidth}\newlength{\sdwidth}
\settowidth{\mswidth}{\textbf{00.0}}
\settowidth{\sdwidth}{\scriptsize$\pm$00.0}
\newcommand{\ms}[2]{\makebox[\mswidth][r]{#1}{\,\scriptsize\color{gray}\makebox[\sdwidth][r]{$\pm$#2}}}
\newcommand{\msb}[2]{\ms{\textbf{#1}}{#2}}
\begin{table*}[t]\centering\small\setlength{\tabcolsep}{3.2pt}
\caption{\textbf{Specialist encoders offer no consistent advantage over the VLM.} At matched budgets, Qwen3-VL with RGB re-projection is best or tied in 19 of 30 cells; specialists lead mainly on ForestNet with few labels and with full training data. \emph{Re-projection}: rank-64 LoRA on the language model and vision encoder, trained from the base model (as in \cref{tab:fewshot}). \emph{TerraMind}: single-task classifier (ViT-B or ViT-L encoder, frozen or fully fine-tuned) on native bands where available (Sentinel-1 VV/VH for QuakeSet and Kuro Siwo, all Sentinel-2 bands for EuroSAT, MAG1C for STARCOP) and on the VLM's true-color images otherwise, so on LCN both models see identical inputs. Balanced accuracy (\%), mean$\pm$SD over 5 repeats; $k$: labeled training tiles. \textbf{Bold}: best per dataset and $k$.}
\label{tab:fewshot_specialist}\vspace{3pt}
\begin{tabular}{@{}lllccccc@{}}\toprule
 & & & \multicolumn{5}{c}{Training samples $k$} \\\cmidrule(lr){4-8}
Dataset & Mod. & Model & 32 & 64 & 128 & 256 & Full \\\midrule
  &  & TerraMind-B, frozen & \msb{76.7}{8.9} & \ms{76.0}{6.7} & \ms{77.0}{6.1} & \ms{79.4}{5.5} & \msb{81.7}{7.2} \\
 &  & TerraMind-B, fine-tuned & \ms{57.0}{3.2} & \ms{66.7}{14.3} & \ms{71.7}{14.4} & \ms{70.3}{11.9} & \ms{70.0}{4.9} \\\addlinespace[1pt]
 &  & TerraMind-L, frozen & \ms{69.2}{12.8} & \ms{76.4}{7.5} & \ms{74.3}{8.9} & \ms{82.1}{8.1} & \ms{80.5}{8.5} \\
 &  & TerraMind-L, fine-tuned & \ms{64.4}{13.0} & \ms{74.3}{7.1} & \ms{67.3}{8.9} & \ms{71.5}{13.1} & \ms{67.3}{7.3} \\
\rowcolor{ours}\multirow{-5}{*}{QuakeSet} & \multirow{-5}{*}{SAR} & Re-projection & \ms{73.8}{10.8} & \msb{82.8}{2.1} & \msb{80.4}{5.5} & \msb{84.4}{0.8} & \ms{81.5}{3.2} \\
\midrule
 &  & TerraMind-B, frozen & \ms{60.0}{8.7} & \ms{63.3}{7.1} & \ms{67.2}{3.0} & \ms{71.2}{3.4} & \ms{75.5}{1.3} \\
 &  & TerraMind-B, fine-tuned & \ms{62.1}{9.7} & \ms{66.4}{6.9} & \ms{71.2}{8.2} & \ms{69.5}{9.6} & \ms{72.8}{2.5} \\\addlinespace[1pt]
 &  & TerraMind-L, frozen & \ms{65.1}{8.9} & \ms{67.9}{5.1} & \ms{73.4}{4.5} & \ms{69.2}{10.7} & \msb{76.4}{1.0} \\
 &  & TerraMind-L, fine-tuned & \ms{66.2}{7.2} & \ms{68.7}{4.0} & \ms{72.9}{1.6} & \ms{70.2}{10.8} & \ms{76.1}{2.3} \\
\rowcolor{ours}\multirow{-5}{*}{Kuro Siwo} & \multirow{-5}{*}{SAR} & Re-projection & \msb{66.6}{9.9} & \msb{68.8}{6.2} & \msb{73.9}{1.8} & \msb{76.5}{1.6} & \ms{75.6}{1.4} \\
\midrule
 &  & TerraMind-B, frozen & \msb{66.9}{3.5} & \msb{67.3}{2.2} & \ms{72.3}{1.0} & \msb{70.9}{2.5} & \ms{68.9}{2.2} \\
 &  & TerraMind-B, fine-tuned & \ms{63.2}{4.9} & \ms{66.5}{2.3} & \ms{70.0}{1.2} & \ms{68.3}{2.9} & \ms{67.8}{3.0} \\\addlinespace[1pt]
 &  & TerraMind-L, frozen & \ms{62.0}{4.0} & \ms{66.9}{3.2} & \msb{73.9}{2.1} & \ms{70.3}{2.1} & \msb{72.1}{2.0} \\
 &  & TerraMind-L, fine-tuned & \ms{57.1}{3.6} & \ms{64.2}{1.3} & \ms{69.7}{3.3} & \ms{68.9}{2.9} & \ms{70.8}{3.7} \\
\rowcolor{ours}\multirow{-5}{*}{ForestNet} & \multirow{-5}{*}{RGB} & Re-projection & \ms{58.4}{8.0} & \ms{63.7}{6.3} & \ms{71.2}{3.5} & \msb{70.9}{4.9} & \ms{71.4}{3.9} \\
\midrule
 &  & TerraMind-B, frozen & \ms{76.1}{4.1} & \ms{82.7}{1.4} & \ms{84.1}{2.5} & \msb{87.6}{1.4} & \ms{90.1}{0.6} \\
 &  & TerraMind-B, fine-tuned & \ms{74.4}{4.6} & \ms{81.8}{3.1} & \ms{83.5}{4.2} & \ms{86.9}{1.0} & \ms{89.0}{1.5} \\\addlinespace[1pt]
 &  & TerraMind-L, frozen & \ms{74.8}{4.9} & \ms{81.8}{1.0} & \msb{84.7}{1.4} & \ms{87.2}{1.4} & \msb{90.5}{0.3} \\
 &  & TerraMind-L, fine-tuned & \ms{74.3}{4.5} & \ms{78.4}{2.6} & \ms{82.7}{2.8} & \ms{87.5}{2.0} & \ms{88.5}{1.5} \\
\rowcolor{ours}\multirow{-5}{*}{LCN} & \multirow{-5}{*}{RGB} & Re-projection & \msb{83.8}{2.7} & \msb{84.7}{2.7} & \ms{84.0}{3.4} & \ms{84.0}{3.7} & \ms{86.2}{1.4} \\
\midrule
 &  & TerraMind-B, frozen & \ms{72.6}{1.3} & \ms{76.8}{3.4} & \ms{77.9}{2.2} & \ms{78.9}{1.0} & \ms{82.9}{0.5} \\
 &  & TerraMind-B, fine-tuned & \ms{70.7}{6.6} & \ms{79.9}{2.9} & \ms{81.8}{2.2} & \ms{83.4}{3.2} & \ms{87.9}{1.2} \\\addlinespace[1pt]
 &  & TerraMind-L, frozen & \ms{70.1}{1.8} & \ms{76.1}{2.2} & \ms{77.5}{1.6} & \ms{78.2}{1.9} & \ms{83.0}{0.8} \\
 &  & TerraMind-L, fine-tuned & \ms{68.5}{5.8} & \ms{75.4}{4.1} & \ms{82.7}{3.7} & \ms{83.6}{4.0} & \ms{86.8}{1.3} \\
\rowcolor{ours}\multirow{-5}{*}{STARCOP} & \multirow{-6}{*}{MS} & Re-projection & \msb{83.8}{8.2} & \msb{91.4}{3.5} & \msb{95.2}{1.2} & \msb{98.1}{0.5} & \msb{99.1}{0.4} \\
\midrule
 &  & TerraMind-B, frozen & \ms{60.7}{2.0} & \ms{69.2}{2.0} & \ms{72.2}{1.5} & \ms{73.1}{1.1} & \ms{90.2}{0.3} \\
 &  & TerraMind-B, fine-tuned & \ms{57.5}{4.2} & \ms{68.4}{4.0} & \ms{78.9}{3.1} & \ms{84.8}{1.8} & \msb{98.8}{0.3} \\\addlinespace[1pt]
 &  & TerraMind-L, frozen & \ms{61.9}{4.9} & \ms{70.9}{2.6} & \ms{74.9}{1.3} & \ms{76.9}{0.7} & \ms{91.1}{0.5} \\
 &  & TerraMind-L, fine-tuned & \ms{61.5}{7.4} & \ms{73.2}{2.1} & \ms{81.0}{1.6} & \ms{84.4}{1.6} & \ms{98.7}{0.2} \\
\rowcolor{ours}\multirow{-5}{*}{EuroSAT} & \multirow{-5}{*}{MS} & Re-projection & \msb{75.1}{5.5} & \msb{77.9}{7.5} & \msb{85.4}{6.6} & \msb{87.6}{6.1} & \ms{97.7}{0.4} \\
\bottomrule
\end{tabular}\end{table*}

To test whether a learned sensor encoder can be adapted to a new task as quickly as re-projection, we repeat the few-shot experiments with TerraMind--Qwen. Although a few hundred training samples may seem far too few to align a vision encoder, we still test this regime to see how far alignment can be stretched. In this setup, as done in \cref{appendix:large_scale_setup}, the frozen TerraMind-1.0-large encoder replaces Qwen's vision encoder and is connected through freshly initialized mergers, with the same LoRA, tiles, budgets and protocol as Qwen (\cref{appendix:fewshot_setup}). The mergers therefore have to learn the alignment to language from the $k$ task samples alone.

\paragraph{The new encoder needs many more labels.} With few labels, TerraMind--Qwen falls far behind re-projection (\cref{tab:fewshot_terramind,tab:fewshot}): averaged over the six tasks, it scores 56.4, 59.3, 61.3 and 64.9 at 32 to 256 samples, against 73.6, 78.2, 81.7 and 83.6. It reaches 81\% of its full-data performance at 256 samples, against 98\% for re-projection, and it is very unstable: standard deviations reach 16--18 points on QuakeSet and ForestNet, and on Kuro Siwo the score falls back to chance at 256 samples. With full data, the gap narrows to 4.5 points on average (80.7 vs.\ 85.2): TerraMind--Qwen is close on QuakeSet ($-0.5$) and furthest behind on ForestNet ($-12.3$).

\paragraph{The cost is the alignment, not the encoder.} The same frozen TerraMind-L encoder with a linear head, the specialist reference of \cref{tab:fewshot_specialist}, averages 67.2 at 32 samples and 77.3 at 256, 10.8 and 12.4 points above TerraMind--Qwen. The encoder's features are therefore useful with few labels; what fails is learning a new connector to the language model from them. With full data, the two are close (80.7 vs.\ 82.3), and, somewhat surprisingly, TerraMind--Qwen is even ahead of the classifier on STARCOP (95.9 vs.\ 83.0) and EuroSAT (95.7 vs.\ 91.1): once enough labels are available to learn the alignment, the same frozen encoder can do better behind a language model than behind a dedicated classification head. On the other hand, re-projection avoids this cost because it reuses the pre-aligned connector of the native encoder, which is consistent with our hypothesis that, with today's data, re-aligning a new encoder costs more than its native encoding brings.

\begin{table*}[t]\centering\small\setlength{\tabcolsep}{4pt}
\caption{\textbf{Few-shot adaptation from a warm start.} As \cref{tab:fewshot}, but initialized from the corpus-trained re-projection adapter selected on validation (\cref{tab:zeroshot_select}); the first row gives its zero-shot test score (ED: EarthDial, EG: EarthGPT). STARCOP and EuroSAT are seen by their initial adapter (\cref{appendix:warm_start_zero_shot}).  Individual per-task differences to the cold start are within the variation across five repeats on the four transfer tasks ($p\geq0.05$, two-sided Welch $t$-test) and significant on STARCOP at 32 and 64 samples; averaged over the transfer tasks, the warm start is consistently ahead when labels are scarcest ($+9.6$ zero-shot, $+3.7$ at 32 samples; \cref{tab:warm_summary}).}
\label{tab:fewshot_warm}\vspace{3pt}
\begin{tabular*}{\textwidth}{@{\extracolsep{\fill}}l cc cc cc rr}\toprule
 & \multicolumn{2}{c}{SAR} & \multicolumn{2}{c}{RGB} & \multicolumn{2}{c}{MS} & {\itshape \% data} & {\itshape \%perf.} \\ \cmidrule(lr){2-3}\cmidrule(lr){4-5}\cmidrule(lr){6-7}\cmidrule(lr){8-9} 
Samples $k$ & QuakeSet & Kuro Siwo & ForestNet & LCN & STARCOP & EuroSAT & \multicolumn{2}{c}{\itshape (avg.)} \\\midrule
\color{gray}0-shot (Warm Init) & \color{gray}49.0$^{\mathrm{EG}}$ & \color{gray}67.6$^{\mathrm{ED}}$ & \color{gray}59.8$^{\mathrm{ED}}$ & \color{gray}68.2$^{\mathrm{ED}}$ & \color{gray}95.8$^{\mathrm{ED}}$ & \color{gray}69.8$^{\mathrm{EG}}$ & {\itshape 0.0} & {\itshape \color{gray}80} \\
32-shot & 80.8\std{3.4} & 71.1\std{5.0} & 65.4\std{4.7} & 80.0\std{6.1} & 96.9\std{1.0} & 80.3\std{3.8} & {\itshape 1.4} & {\itshape 93} \\
64-shot & 82.1\std{6.2} & 74.0\std{4.5} & 66.6\std{5.0} & 80.4\std{6.9} & 96.4\std{1.1} & 83.0\std{3.3} & {\itshape 2.7} & {\itshape 95} \\
128-shot & 82.4\std{3.6} & 71.8\std{4.3} &74.0\std{2.2} & 79.0\std{5.2} & 96.7\std{1.6} & 86.1\std{4.0} & {\itshape 5.4} & {\itshape 96} \\
256-shot & 84.5\std{0.8} & 76.0\std{2.8} & 70.3\std{1.9} & 79.7\std{4.1} & 98.0\std{0.9} & 89.9\std{3.0} & {\itshape 10.8} & {\itshape 98} \\
\midrule
Full Data & 84.5\std{0.8} & 74.2\std{0.5} & 70.3\std{9.2} & 86.3\std{2.6} & 99.3\std{0.3} & 96.5\std{1.9} &  {\itshape 100.0} &  {\itshape 100} \\
Best Encoder Baseline & 80.5\std{8.5} & 76.4\std{1.0} & 72.1\std{2.0} & 90.5\std{0.3} & 83.0\std{0.8} & 91.1\std{0.5} & {\itshape 100.0} & {\itshape 97} \\
\midrule\textit{Full train size} & 2,266 & 4,000 & 1,206 & 1,546 & 3,169 & 18,880 & & \\
\bottomrule\end{tabular*}\end{table*}

\subsection{Specialist TerraMind Baselines.}
\label{appendix:tm_fss}

As a non-VLM reference, TerraMind-1.0-base and TerraMind-1.0-large~\citep{jakubik2025terramind} are also trained as single-task classifiers, each either frozen with a trained linear head or fully fine-tuned. This gives 300 runs per encoder and 600 in total: six tasks, two modes, five budgets and five repeats.

\begin{itemize}
    \item \emph{Inputs}: native inputs where available. QuakeSet and Kuro Siwo use Sentinel-1 VV/VH in decibels, EuroSAT all Sentinel-2 L1C bands, LCN the Sentinel-2 blue, green and red bands of both dates (the same true-color images the VLM receives), and ForestNet RGB. STARCOP adds MAG1C through a small CNN trained from scratch, so its frozen variant is not a pure linear probe.
    \item \emph{Pooling}: final tokens are mean-pooled; temporal tasks concatenate [before, after, after$-$before, $|$after$-$before$|$].
    \item \emph{Training}: AdamW with learning rate $10^{-5}$ for the encoder and $10^{-3}$ for the head, weight decay $10^{-2}$, clipping at 1.0, and 10 warm-up updates followed by cosine decay, in BF16, with an effective batch of 16. Runs use the same tiles, validation and test pools and stopping rule as the VLMs.
    \item \emph{Prediction}: the argmax over class logits, with no generation or parsing.
\end{itemize}

\paragraph{Choice of the reference configuration.}
The four configurations are close on average: with full training data, frozen TerraMind-L scores 82.3, frozen TerraMind-B 81.6, fine-tuned TerraMind-L 81.4 and fine-tuned TerraMind-B 81.1 over the six tasks, and the same ordering holds when averaging over all budgets (75.3, 75.0, 74.6 and 74.0). We use the best of them on average, frozen TerraMind-L, as the single reference in \cref{tab:fewshot}, for every task. A single configuration mirrors the VLM side, which also uses one recipe for all tasks; choosing a different configuration per task would amount to tuning the baseline on the test set. Because the choice is made on average test scores, it can only favor the specialist, and \cref{tab:fewshot_specialist} reports all four configurations.

\paragraph{Frozen or fine-tuned depends on the task.}
Neither mode dominates. Fine-tuning the encoder pays off clearly on EuroSAT, the task with by far the most labels (18{,}880 tiles): with full data, both fine-tuned encoders reach 98.7--98.8 against 90.2--91.1 frozen, and fine-tuned TerraMind-L is ahead from 64 samples on (73.2 vs.\ 70.9). It also helps on STARCOP (86.8 vs.\ 83.0 for TerraMind-L with full data), where the MAG1C branch is trained from scratch in both modes. On QuakeSet the picture reverses: fine-tuning is unstable, with standard deviations of up to 14 points, and ends well below the frozen encoder (67.3 vs.\ 80.5 for TerraMind-L, 70.0 vs.\ 81.7 for TerraMind-B). On Kuro Siwo, ForestNet and LCN, the two modes are within three points of each other with full data, with a small edge for the frozen encoder. Model size matters little: TerraMind-L is not systematically better than TerraMind-B, and frozen TerraMind-B is the best specialist on QuakeSet with full data (81.7).

\paragraph{Comparison with the VLM at matched budgets.}
Taking the best specialist configuration separately for every task and budget, the VLM is best or tied in 19 of the 30 cells. It is ahead at every budget up to 256 samples on Kuro Siwo, STARCOP and EuroSAT, by the widest margin on STARCOP, and from 64 samples on QuakeSet. The specialists are stronger on ForestNet with few labels and on LCN from 128 samples; with full data, the best specialist per task is ahead on five of six tasks, by about one point or less except on LCN ($-4.3$) and EuroSAT ($-1.1$). LCN is the one task where both models receive exactly the same true-color images, so it isolates the model rather than the input: there, the VLM is clearly better with few labels (83.8 and 84.7 vs.\ at most 76.1 and 82.7 at 32 and 64 samples), and the specialist becomes better once more labels are available.

\subsection{Warm Starts from Corpus Adapters}
\label{appendix:warm_start_zero_shot}

\paragraph{Selecting the initial adapter.} For each downstream task, we apply the three corpus-trained re-projection adapters zero-shot and select the one with the highest balanced accuracy on the task's validation split (\cref{tab:zeroshot_select}); test scores play no role. The rule picks EarthDial for Kuro Siwo, ForestNet, LCN and STARCOP, and EarthGPT for QuakeSet and EuroSAT. STARCOP and EuroSAT are part of the selected adapter's training data (EarthDial and EarthGPT, respectively), so we report them separately as \emph{seen} tasks. QuakeSet is also in EarthDial's training data, but its selected initialization is the EarthGPT adapter, so it counts as a \emph{transfer} task together with Kuro Siwo, ForestNet and LCN. Zero-shot, the BigEarthNet.txt and EarthGPT adapters are near chance on the transfer tasks, while the EarthDial adapter partly transfers (67.6 on Kuro Siwo, 59.8 on ForestNet, 68.2 on LCN); on the seen tasks, the selected adapters are far above chance (95.8 on STARCOP, 69.8 on EuroSAT).

\begin{table*}[t]\centering\small\setlength{\tabcolsep}{5pt}
\caption{\textbf{Choosing the warm-start adapter.} Zero-shot balanced accuracy (\%) of the base model and of each corpus-trained re-projection adapter. The adapter with the highest \emph{validation} score (bold) initializes warm-start training (\cref{tab:fewshot_warm}); test scores are shown for reference only and were not used for selection}
\label{tab:zeroshot_select}\vspace{3pt}
\begin{tabular}{l cccc cccc}\toprule
 & \multicolumn{4}{c}{Validation} & \multicolumn{4}{c}{Test} \\\cmidrule(lr){2-5}\cmidrule(lr){6-9}
Dataset & Base & ED & EG & BEN & Base & ED & EG & BEN \\\midrule
QuakeSet & 50.5 & 47.1 & \textbf{61.3} & 50.0 & 50.0 & 46.7 & \textbf{49.0} & 50.0 \\
Kuro Siwo & 50.0 & \textbf{71.4} & 50.0 & 50.0 & 50.0 & \textbf{67.6} & 50.0 & 50.0 \\
ForestNet & 37.5 & \textbf{50.8} & 33.3 & 36.3 & 48.2 & \textbf{59.8} & 33.3 & 45.4 \\
LandCoverNet & 65.1 & \textbf{70.1} & 60.3 & 33.3 & 58.0 & \textbf{68.2} & 65.9 & 33.3 \\
STARCOP & 52.3 & \textbf{93.8} & 64.5 & 54.7 & 54.3 & \textbf{95.8} & 59.7 & 52.7 \\
EuroSAT & 46.3 & 55.6 & \textbf{70.0} & 37.8 & 43.3 & 52.3 & \textbf{69.8} & 39.1 \\
\bottomrule\end{tabular}\end{table*}

\paragraph{Per-task results.} \Cref{tab:fewshot_warm} reports the warm-start runs with the same budgets, repeats and sample draws as the cold starts in \cref{tab:fewshot}, and \cref{tab:warm_summary} averages them. Relative to the cold start, the warm start helps most with 32 samples: by $+7.0$ points on QuakeSet and ForestNet, $+4.5$ on Kuro Siwo, $+5.2$ on EuroSAT and $+13.1$ on STARCOP. The gains shrink with more labels, and from 256 samples on, both starts are within about two points on every task except LCN. There, starting from the EarthDial adapter costs 3.8--5.0 points at every budget up to 256 samples, and only with full data do the two starts meet again. On the transfer tasks, none of these per-task differences is significant ($p<0.05$, two-sided Welch $t$-test over five repeats); on STARCOP, the gains at 32 and 64 samples are. Averages over the four transfer tasks are therefore the more reliable summary: $+9.6$ points zero-shot, $+3.7$ at 32 samples, and within $\pm1.4$ from 64 samples on.

\paragraph{The choice of initialization matters.} The validation rule is not always the best choice (\cref{tab:warm_selection}). On EuroSAT, it selects EarthGPT, whose training data contains EuroSAT as RGB images, yet the EarthDial adapter, second on validation, is the better start at every budget from 32 to 256 samples, significantly so at 32--128, and even the BigEarthNet.txt adapter, last on validation, is ahead of the selected one at every budget. Both were trained on Sentinel-2 imagery in the same rendered views that the EuroSAT task uses. A selection rule based on validation scores after a few fine-tuning steps, rather than on zero-shot answers, would likely pick better initializations; we leave this to future work.

\begin{table*}[t]\centering\small\setlength{\tabcolsep}{4pt}
\caption{\textbf{Zero-shot validation score is a poor guide to the best warm start.} EuroSAT (10 classes) few-shot balanced accuracy (\%, mean$\pm$std over 5 seeds) when fine-tuning starts from the base model or from each corpus-trained re-projection adapter. \emph{Zero-shot}: balanced accuracy of the starting point before fine-tuning, on validation (used for selection) and test. The validation rule picks EarthGPT (shaded), whose training data contains EuroSAT. Yet the EarthDial adapter, second zero-shot, is the best initialization from 32 to 256 samples and significantly better than the validation choice at 32--128; the BigEarthNet.txt adapter, lowest zero-shot, is also ahead of it at every budget. Every warm start beats the base model up to 256 samples; with full data, the gap closes. \textbf{Bold}: best per $k$; $^\dagger$: better than the validation choice (two-sided Welch $t$-test, $p<0.05$).}
\label{tab:warm_selection}\vspace{3pt}
\begin{tabular}{l cc ccccc}\toprule
 & \multicolumn{2}{c}{Zero-shot} & \multicolumn{5}{c}{Training samples $k$} \\\cmidrule(lr){2-3}\cmidrule(lr){4-8}
Initialization & Val. & Test & 32 & 64 & 128 & 256 & Full \\\midrule
Base model (cold start) & 46.3 & 43.3 & 75.1\std{5.5} & 77.9\std{7.5} & 85.4\std{6.6} & 87.6\std{6.1} & 97.7\std{0.4} \\
\midrule
\rowcolor{ours}EarthGPT {\scriptsize(val. choice)} & 70.0 & 69.8 & 80.3\std{3.8} & 83.0\std{3.3} & 86.1\std{4.0} & 89.9\std{3.0} & 96.5\std{1.9} \\
EarthDial & 55.6 & 52.3 & \textbf{86.6}$^\dagger$\std{2.3} & \textbf{90.5}$^\dagger$\std{1.6} & \textbf{92.2}$^\dagger$\std{2.1} & \textbf{92.5}\std{1.5} & 97.3\std{0.7} \\
BigEarthNet.txt & 37.8 & 39.1 & 85.9$^\dagger$\std{1.5} & 84.6\std{8.6} & 89.2\std{2.7} & 91.8\std{1.3} & \textbf{98.0}\std{0.5} \\
\bottomrule\end{tabular}\end{table*}

\subsection{Composing Task and Sensor Skills by Merging Adapters}
\label{appendix:merge}

\begin{figure}[t]
  \centering
  \includegraphics[width=\columnwidth]{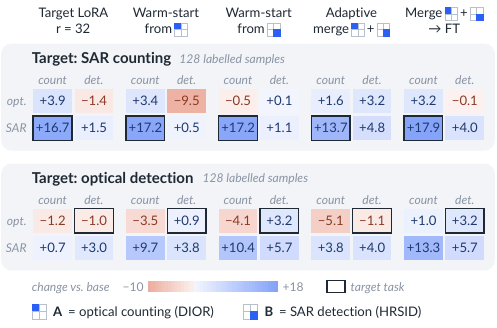}
    \caption{\textbf{Merging adapters keeps source skills at no cost on the target.} Two source adapters, \textbf{A} (optical counting, DIOR) and \textbf{B} (SAR detection, HRSID), are combined to reach two unseen task--sensor targets, SAR counting (top) and optical detection (bottom), with 128 labelled target samples. Columns are initializations for fine-tuning on the target: a LoRA trained from scratch (rank 32, matching the rank of the merged adapter), a warm start from A or from B, an adaptive merge of A and B (for reference; \cref{tab:merge}), and the uniform merge $\tfrac12$A$+\tfrac12$B followed by fine-tuning. Each cell is the change relative to the base model on one of the four tasks (rows: sensor; columns: task), mean over five seeds; the boxed cell is the target. On the target, fine-tuning from the merge matches the best single-adapter warm start (SAR counting $+17.9$ vs.\ $+17.2$, not significant; optical detection $+3.2$ vs.\ $+3.2$). Unlike training from scratch or from a single source, it loses at most 0.1 points on any of the other three tasks in both settings.}
\label{fig:merge}
\end{figure}

\Cref{sec:transfer_axes} shows that adapters sharing either the task or the sensor with a target are useful initializations. Here we test whether the two can be combined. We train two source adapters on ship imagery, each covering one task on one sensor: $\mathcal{A}$, optical counting (DIOR), and $\mathcal{B}$, SAR detection (HRSID). We then target the two missing combinations, SAR counting and optical detection, with 128 labeled samples and five repeats, and compare several initializations for fine-tuning on the target: a LoRA trained from scratch (rank 16, and rank 32 to match the rank of the merged adapter), a warm start from $\mathcal{A}$ or from $\mathcal{B}$, and the uniform merge $\tfrac12\mathcal{A}+\tfrac12\mathcal{B}$ followed by fine-tuning (Merge$\to$FT), which follows the merge-as-initialization recipe of \citet{vaina2026mashup}. For reference, we also report adaptive merging~\citep{liu2026appealrealityrecyclingloras}, whose merging coefficients are tuned on the same 128 target samples. \Cref{tab:merge} reports absolute scores on all four tasks; \cref{fig:merge} shows the same results as changes relative to the base model.

\paragraph{On the target, merging is on par with the best single source.}
Fine-tuning from the merge reaches 54.5 on SAR counting, slightly ahead of the best single-source warm start (53.8, not significant), and 50.9 on optical detection, the same as the warm start from $\mathcal{B}$. On optical detection, both Merge$\to$FT and the warm start from $\mathcal{B}$ are significantly better than the best target-only LoRA (48.3). The practical advantage is that merging does not require choosing a source in advance, which matters because zero-shot scores are an unreliable guide to the best initialization (\cref{fig:warm_selection}).

\paragraph{Merging keeps the source skills.}
The clearer difference lies in the other three tasks. Training from scratch or from a single source costs up to 11.8 points on at least one non-target task, whereas Merge$\to$FT loses at most 0.1 points on any of them in both settings (\cref{fig:merge}). Averaged over the three non-target tasks, it scores 38.8 and 39.4, against at most 36.7 for the single-source warm starts, and it has the best average over all four tasks in both settings (42.7 and 42.3), significantly better than every single-source warm start when SAR counting is the target. Merging alone, without fine-tuning, does not transfer: the merged adapter stays close to the base model on both targets (35.9 vs.\ 36.6 and 46.5 vs.\ 47.7) and dilutes the zero-shot counting transfer of $\mathcal{A}$ (48.8). Its value lies in serving as an initialization that already holds both skills.
\begin{table}[t]\centering\small\setlength{\tabcolsep}{3.5pt}
\caption{\textbf{Warm starts help most when labels are scarcest.} Mean balanced accuracy (\%) when few-shot training starts from the base model (\emph{Cold}) or from the corpus-trained re-projection adapter chosen by zero-shot validation score (\emph{Warm}). \emph{Transfer}: QuakeSet, Kuro Siwo, ForestNet, LCN, absent from the initial adapter's training corpus. \emph{Seen}: STARCOP and EuroSAT, part of it (EarthDial and EarthGPT, respectively). $k{=}0$: zero-shot. Per-task results and significance in \cref{tab:fewshot_warm}.}
\label{tab:warm_summary}\vspace{3pt}
\begin{tabular*}{\columnwidth}{@{\extracolsep{\fill}}r ccc ccc@{}}\toprule
 & \multicolumn{3}{c}{Transfer} & \multicolumn{3}{c}{Seen}\\\cmidrule(lr){2-4}\cmidrule(l){5-7}
$k$ & Cold & Warm & $\Delta$ & Cold & Warm & $\Delta$ \\\midrule
0 & 51.5 & 61.1 & \textcolor{ForestGreen}{+9.6} & 48.8 & 82.8 & \textcolor{ForestGreen}{+34.0} \\
32 & 70.6 & 74.3 & \textcolor{ForestGreen}{+3.7} & 79.4 & 88.6 & \textcolor{ForestGreen}{+9.2} \\
64 & 75.0 & 75.8 & \textcolor{ForestGreen}{+0.8} & 84.6 & 89.7 & \textcolor{ForestGreen}{+5.1} \\
128 & 77.4 & 76.8 & \textcolor{BrickRed}{\textminus0.6} & 90.3 & 91.4 & \textcolor{ForestGreen}{+1.1} \\
256 & 79.0 & 77.6 & \textcolor{BrickRed}{\textminus1.4} & 92.9 & 94.0 & \textcolor{ForestGreen}{+1.1} \\
\midrule
Full & 78.7 & 78.8 & \textcolor{ForestGreen}{+0.1} & 98.4 & 97.9 & \textcolor{BrickRed}{\textminus0.5} \\
\bottomrule\end{tabular*}\end{table}

\paragraph{Scope.}
These are modest gains from a single testbed with two tasks and two sensors, and the SAR-detection source $\mathcal{B}$ is weak (22.4 vs.\ 21.2 for the base model on its own task). We therefore read the result as an encouraging sign that skills learned on different tasks and sensors can be combined in weight space at no cost on the target, in line with merge-as-initialization results for language models~\citep{vaina2026mashup}. Testing it on more task--sensor pairs, and against a random-adapter initialization to separate relevance from regularization, which \citet{liu2026appealrealityrecyclingloras} find to perform similarly to recycled adapters in language models, is left for future work.

\providecolor{tgt}{gray}{0.90}
\providecommand{\std}[1]{{\,\scriptsize\color{gray}$\pm$#1}}
\begin{table*}[t]\centering\small\setlength{\tabcolsep}{5pt}
\caption{\textbf{Composing task and sensor skills by merging LoRAs.} Two source adapters each cover one task and one sensor: $\mathcal{A}$ = optical counting (DIOR), $\mathcal{B}$ = SAR detection (HRSID). We target the two missing combinations, SAR counting (HRSID) and optical detection (DIOR), with 128 labeled target samples. Mean$\pm$SD over 5 repeats (the base model is evaluated with sampling); shaded: target task of the block. Merge$\to$FT initializes from $\tfrac12\mathcal{A}+\tfrac12\mathcal{B}$ and fine-tunes on the target; the rank-32 target LoRA matches its parameter count. On the target task, Merge$\to$FT matches the best single-source warm start, and it has the best average over all four tasks in both blocks. Adaptive merging~\citep{liu2026appealrealityrecyclingloras} is shown for reference only. \textbf{Bold}: best per block. $^\dagger$: better than the best target-only LoRA; $^*$: Avg.\ better than every single-source warm start (Welch $t$-test, $p<0.05$). Avg.: mean over all four tasks.}
\label{tab:merge}\vspace{3pt}
\begin{tabular}{l cc cc c}\toprule
 & \multicolumn{2}{c}{Source tasks} & \multicolumn{2}{c}{Target tasks} & \\
\cmidrule(lr){2-3}\cmidrule(lr){4-5}
 & DIOR count & HRSID det. & HRSID count & DIOR det. & \\
Method & \scriptsize(opt.$\cdot$count, $\mathcal{A}$) & \scriptsize(SAR$\cdot$det., $\mathcal{B}$) & \scriptsize(SAR$\cdot$count) & \scriptsize(opt.$\cdot$det.) & Avg. \\\midrule
\multicolumn{6}{l}{\textit{No target data}}\\
Qwen3-VL (base) & 40.3\std{0.6} & 21.2\std{0.6} & 36.6\std{0.5} & 47.7\std{1.2} & 36.5\std{0.4} \\
LoRA $\mathcal{A}$ & 44.5\std{0.9} & 23.5\std{0.6} & 48.8\std{3.3} & 43.3\std{2.5} & 40.0\std{0.4} \\
LoRA $\mathcal{B}$ & 29.4\std{4.9} & 22.4\std{0.3} & 10.4\std{7.2} & 46.6\std{1.0} & 27.2\std{2.5} \\
Multi-task $\mathcal{A}\cup\mathcal{B}$ & 46.5\std{1.0} & 21.3\std{1.8} & 48.7\std{2.4} & 42.1\std{3.6} & 39.6\std{2.0} \\
Merge $\frac12\mathcal{A}+\frac12\mathcal{B}$ & 40.7\std{2.6} & 28.2\std{0.5} & 35.9\!\std{\!10.1} & 46.5\std{0.6} & 37.8\std{1.9} \\
\midrule\multicolumn{6}{l}{\textit{Target: HRSID count (SAR$\cdot$count), 128 samples}}\\
Target LoRA, $r{=}16$ & 41.6\std{2.1} & 20.1\std{1.2} & \cellcolor{tgt}52.2\std{0.3} & 35.9\std{11.2} & 37.5\std{3.4} \\
Target LoRA, $r{=}32$ & 44.2\std{0.8} & 22.7\std{0.4} & \cellcolor{tgt}53.3\std{0.7} & 46.3\std{1.0} & 41.6\std{0.2} \\
Warm-start $\mathcal{A}\to$FT & 43.7\std{1.1} & 21.7\std{1.4} & \cellcolor{tgt}53.8\std{0.9} & 38.2\std{6.0} & 39.4\std{1.8} \\
Warm-start $\mathcal{B}\to$FT & 39.8\std{1.1} & 22.3\std{0.9} & \cellcolor{tgt}53.8\std{0.7} & 47.8\std{1.1} & 40.9\std{0.3} \\
Adaptive merge & 41.9\std{1.4} & 26.0\std{0.7} & \cellcolor{tgt}50.3\std{1.6} & 50.9\std{1.0} & 42.3\std{0.6} \\
Merge$\to$FT & 43.5\std{1.3} & 25.2\std{0.9} & \cellcolor{tgt}\textbf{54.5}\std{1.0} & 47.6\std{1.0} & \textbf{42.7}$^{*}$\std{0.1} \\
\midrule\multicolumn{6}{l}{\textit{Target: DIOR detection (opt.$\cdot$det.), 128 samples}}\\
Target LoRA, $r{=}16$ & 35.3\std{3.2} & 22.1\std{1.6} & 44.6\std{1.4} & \cellcolor{tgt}48.3\std{0.7} & 37.6\std{1.5} \\
Target LoRA, $r{=}32$ & 39.1\std{0.6} & 24.2\std{0.6} & 37.3\std{1.1} & \cellcolor{tgt}46.7\std{0.6} & 36.8\std{0.5} \\
Warm-start $\mathcal{A}\to$FT & 36.8\!\std{\!10.5} & 25.0\std{0.5} & 46.3\std{5.4} & \cellcolor{tgt}48.6\std{0.7} & 39.2\std{3.0} \\
Warm-start $\mathcal{B}\to$FT & 36.2\std{1.4} & 26.9\std{1.3} & 47.0\std{0.7} & \cellcolor{tgt}\textbf{50.9}$^\dagger$\std{0.5} & 40.3\std{0.2} \\
Adaptive merge & 35.2\std{5.7} & 25.2\std{1.7} & 40.4\std{5.9} & \cellcolor{tgt}46.6\std{1.1} & 36.9\std{3.0} \\
Merge$\to$FT & 41.3\std{2.1} & 26.9\std{0.8} & 49.9\std{0.7} & \cellcolor{tgt}\textbf{50.9}$^\dagger$\std{1.1} & \textbf{42.3}\std{1.0} \\
\bottomrule\end{tabular}\end{table*}

\subsection{Few-shot Results with Gemma 4}
\label{appendix:gemma_few}

To test whether the few-shot results depend on the base model, we repeat the downstream experiments with Gemma~4 E4B~\citep{gemmateam2026gemma4technicalreport}, using the same tiles, budgets, repeats and protocol as for Qwen3-VL and a LoRA of the same rank (\cref{appendix:fewshot_setup}; \cref{tab:fewshot_gemma,tab:extra_channels_gemma}).

\paragraph{Same shape, different starting point.} Zero-shot, Gemma~4 is the stronger base model, reaching 65\% of its full-data performance against 60\% for Qwen3-VL. With few labels it learns more slowly: averaged over the six tasks, it scores 65.7, 74.0, 77.0 and 80.8 at 32 to 256 samples, 2.8 to 7.9 points below Qwen3-VL (73.6, 78.2, 81.7, 83.6). With full data the two models are on par (85.6 vs.\ 85.2), within 2.8 points on every task. The overall shape is the same: performance rises steeply up to 64--128 samples and reaches 95\% of full-data performance at 256, against 98\% for Qwen3-VL.

\paragraph{Rendered views behave the same way.} The MAG1C view on STARCOP again brings large, significant gains at every budget ($+21.7$ to $+28.7$ points from 32 to 256 samples, $+10.7$ with full data), and with MAG1C, 256 samples exceed RGB-only training on all 3{,}169 samples. On EuroSAT, the spectral-index views change balanced accuracy by $+0.4$ to $+7.7$ points, never significantly, and the effect vanishes at 256 samples and with full data. Both findings of \cref{appendix:rgb_vs_views} thus hold for a second base model.

\begin{table*}[t]\centering\small\setlength{\tabcolsep}{4pt}
\caption{\textbf{Few-shot adaptation with Gemma~4.} Gemma~4 E4B + LoRA on RGB-reprojected inputs, trained on the same $k$-sample selections as Qwen3-VL (\cref{tab:fewshot}); balanced accuracy (\%), mean$\pm$SD over 5 repeats; columns as in \cref{tab:fewshot}. The zero-shot base model is stronger than Qwen3-VL (65\% vs.\ 60\% of full-data performance); performance rises steeply up to 64--128 samples and reaches 95\% of full-data performance at 256 samples (1.4--21\% of the training data).}
\label{tab:fewshot_gemma}\vspace{3pt}
\begin{tabular*}{\textwidth}{@{\extracolsep{\fill}}l cc cc cc rr}\toprule
 & \multicolumn{2}{c}{SAR} & \multicolumn{2}{c}{RGB} & \multicolumn{2}{c}{MS} & {\itshape \% data} & {\itshape \%perf.} \\ \cmidrule(lr){2-3}\cmidrule(lr){4-5}\cmidrule(lr){6-7}\cmidrule(lr){8-9} 
Samples $k$ & QuakeSet & Kuro Siwo & ForestNet & LCN & STARCOP & EuroSAT & \multicolumn{2}{c}{\itshape (avg.)} \\\midrule
\color{gray}0-shot (Base Model) & \color{gray}54.9\std{0.0} & \color{gray}50.0\std{0.0} & \color{gray}49.5\std{0.0} & \color{gray}73.0\std{0.0} & \color{gray}60.0\std{0.0} & \color{gray}40.1\std{0.0} & {\itshape \color{gray}0.0} & {\itshape \color{gray}65} \\
32-shot & 58.9\!\std{\!11.8} & 56.8\std{9.5} & 63.0\std{4.9} & 77.1\std{9.4} & 76.7\std{6.2} & 61.9\std{9.9} & {\itshape 1.4} & {\itshape 78} \\
64-shot & 83.1\std{1.9} & 72.8\std{3.1} & 59.9\std{7.4} & 79.7\std{3.5} & 79.5\std{5.8} & 69.2\std{8.5} & {\itshape 2.7 }& {\itshape 87} \\
128-shot & 82.5\std{5.0} & 71.3\!\std{\!12.0} & 59.2\std{5.9} & 83.5\std{2.7} & 87.6\std{6.2} & 78.0\!\std{\!10.7} & {\itshape 5.4} & {\itshape 90} \\
256-shot & 76.8\std{5.6} & 79.2\std{0.9} & 67.1\std{4.7} & 83.2\std{2.5} & 93.0\std{6.9} & 85.3\std{4.5} & {\itshape 10.8} & {\itshape 95} \\
\midrule
Full Data & 83.6\std{1.8} & 77.0\std{0.7} & 68.6\std{7.0} & 86.9\std{0.9} & 99.2\std{0.3} & 98.2\std{0.4} & {\itshape 100.0} & {\itshape 100} \\
Best Encoder Baseline & 80.5\std{8.5} & 76.4\std{1.0} & 72.1\std{2.0} & 90.5\std{0.3} & 83.0\std{0.8} & 91.1\std{0.5} & {\itshape 100.0} & {\itshape 97} \\
\midrule\textit{Full train size} & 2266 & 4000 & 1206 & 1546 & 3169 & 18880 & & \\
\bottomrule\end{tabular*}\end{table*}

\begin{table}[t]\centering\footnotesize\renewcommand{\arraystretch}{1.1}
\caption{\textbf{Rendered views with Gemma~4 follow the Qwen3-VL pattern.} Balanced accuracy (\%, mean$\pm$SD over 5 repeats; same training selections in both arms) of Gemma~4 E4B + LoRA with RGB only vs.\ RGB plus rendered views. \emph{STARCOP}: the MAG1C view improves balanced accuracy by 11--29 points at every budget, significantly in all cases; RGB-only training stays near chance at 32 samples, and with MAG1C, 128 samples come within 1 point of RGB-only training on all 3{,}169 samples and 256 samples exceed it. \emph{EuroSAT}: the spectral-index views give 4--8 point gains at 32--128 samples, none significant, and the effect disappears at 256 samples and with full data, as for Qwen3-VL (\cref{tab:extra_channels}). $\Delta$: views minus RGB only, from unrounded means; $^\dagger$: significant ($p<0.05$, two-sided Welch $t$-test).}
\label{tab:extra_channels_gemma}\vspace{3pt}
\begin{tabular*}{\columnwidth}{@{\extracolsep{\fill}}l ccc@{}}\toprule
$k$ & RGB only & RGB + views & $\Delta$ \\\midrule
\multicolumn{4}{@{}l}{\makebox[0pt][l]{\textbf{STARCOP} \,{\color{gray}view: MAG1C}}}\\[1pt]
32 & 50.8\std{1.2} & 76.7\std{6.2} & $+$25.9$^\dagger$ \\
64 & 57.8\std{8.2} & 79.5\std{5.8} & $+$21.7$^\dagger$ \\
128 & 58.9\!\std{\!12.1} & 87.6\std{6.2} & $+$28.7$^\dagger$ \\
256 & 71.1\!\std{\!14.5} & 93.0\std{6.9} & $+$22.0$^\dagger$ \\
Full & 88.5\std{3.0} & 99.2\std{0.3} & $+$10.7$^\dagger$ \\\midrule
\multicolumn{4}{@{}l}{\makebox[0pt][l]{\textbf{EuroSAT} \,{\color{gray}views: five spectral renderings}}}\\[1pt]
32 & 54.2\std{5.9} & 61.9\std{9.9} & $+$7.7 \\
64 & 62.4\std{7.8} & 69.2\std{8.5} & $+$6.8 \\
128 & 74.4\std{8.2} & 78.0\!\std{\!10.7} & $+$3.6 \\
256 & 84.9\std{5.9} & 85.3\std{4.5} & $+$0.4 \\
Full & 97.7\std{0.8} & 98.2\std{0.4} & $+$0.5 \\\bottomrule
\end{tabular*}\end{table}

\begin{table}[t]\centering\footnotesize\setlength{\tabcolsep}{3pt}
\caption{\textbf{Published numbers for reference.} In-domain results of the RGB re-projection baseline (\emph{Re-proj.}, \cref{tab:transfer_full}) next to the numbers reported for each corpus's own model (\emph{Reported}: InternVL on the BigEarthNet.txt benchmark split, EarthDial, EarthGPT). Base models, recipes, test sets and some metrics differ, so this is not a controlled comparison.}
\label{tab:reported}\vspace{3pt}
\begin{tabular*}{\columnwidth}{@{\extracolsep{\fill}}llcc@{}}\toprule
Track & Metric & Reported & Re-proj. \\\midrule
\multicolumn{4}{@{}l}{\makebox[0pt][l]{\emph{BigEarthNet.txt} (InternVL)}} \\
Binary & Acc. & 73.3 & 78.8 \\
MCQ & Acc. & 65.8 & 82.8 \\
Boxes & mIoU & 52.4 & 63.7 \\
Captioning & BLEU-4 & 34.0 & 45.8 \\\midrule
\multicolumn{4}{@{}l}{\makebox[0pt][l]{\emph{EarthDial}}} \\
fMoW & Acc. & 70.0 & 77.2 \\
Dubai-CC & ROUGE-L & 30.7 & 35.0 \\
LEVIR-CC & ROUGE-L & 30.5 & 31.3 \\
RSICD & ROUGE-L & 27.6 & 49.2 \\
UCM & ROUGE-L & 34.2 & 40.5 \\
HIT-UAV grounding & @0.5 & 2.6 & 15.8 \\
HIT-UAV region & ROUGE-L & 61.8 & 63.5 \\
QuakeSet & Acc. & 57.5 & 93.0 \\
SAR-Ship region & ROUGE-L & 63.1 & 98.0 \\
SRSDD region & ROUGE-L & 68.8 & 87.4 \\
BigEarthNet-S2 & Acc./F1 & 69.9 & 80.3 \\
LCZ & Acc. & 60.7 & 76.2 \\
TreeSat & Acc. & 56.6 & 68.5 \\
STARCOP & Acc. & 77.1 & 97.7 \\
UHI temperature & Acc. & 56.8 & 86.1 \\\midrule
\multicolumn{4}{@{}l}{\makebox[0pt][l]{\emph{EarthGPT}}} \\
NWPU-RESISC45 & Acc. & 93.8 & 92.7 \\
CLRS & Acc. & 77.4 & 76.9 \\
RSVQA-HR & Acc. & 72.1 & 79.7 \\
NWPU-Captions & CIDEr-D & 192.6 & 195.5 \\
DIOR-RSVG & Pr@0.5 & 76.7 & 87.0 \\
MAR20 HBB & AP@50 / F1 & 90.1 & 96.6 \\
MAR20 OBB & AP@50 / F1 & 87.9 & 93.4 \\\bottomrule
\end{tabular*}\end{table}

\subsection{Expanded Limitations Discussion}
\label{appendix:limitations_full}

\paragraph{Statistical scope.} Each large-scale configuration is a single training run; our bootstrap intervals cover test-set sampling only (\cref{appendix:large_scale_evaluation}), so we rely on patterns across tracks rather than single-track gaps. The few-shot results average five repeats with different training draws (\cref{appendix:fewshot_evaluation}).

\paragraph{Pretraining exposure.} Because Qwen3-VL, Gemma~4, and the frontier models do not disclose their pretraining data, they may have been trained on public benchmark images. While exposure in the shared language model affects all variants equally, exposure in the native vision encoder may favor re-projection over replacing the encoder.

\paragraph{Information loss and input cost.} Rendering bands as color-mapped images loses absolute radiometry and fine spectral detail. Our tasks rarely need either. We do not test tasks that do, such as hyperspectral retrieval, physical parameter regression or calibrated SAR measurement, where native-band encoders may have an advantage. We leave this out for future work. Rendered views help most when they show something RGB cannot, like the MAG1C methane map, so their value depends on such products being available. Each extra view also lengthens the input: a six-view EarthDial record takes about 1{,}700 tokens instead of 360.

\paragraph{Baselines.} We test each learned encoder in a single setup: the encoder is frozen and only new mergers are trained, in one stage. Other setups could narrow the gap, such as a separate alignment stage before adapting the encoder~\citep{shi2025eagle}, or keeping the native encoder next to a sensor-specific one. We also use one training recipe for all variants without tuning it per variant, which may favor some of the architectures.

\paragraph{Breadth of the transfer experiments.} The million-sample results rest on one base model and size (Qwen3-VL-4B); the second model, Gemma~4, is tested only in the few-shot setting. The six downstream benchmarks cover classification only, and the task--sensor transfer and merging experiments use a single testbed with two tasks and two sensors. Training corpora also overlap partly with each other's test sets; we exclude affected tracks from cross-corpus means but cannot rule out finer-grained overlap.

\paragraph{Evaluation.} For comparability, we reproduce the metrics of the source benchmarks, some of which have known weaknesses (\cref{appendix:large_scale_evaluation}). We also evaluate each track with a single prompt and we do not test robustness to rephrased questions or alternative prompt templates. Frontier-model results reflect the model versions and API settings at evaluation time.

\end{document}